\documentclass[10pt,twocolumn,letterpaper]{article}

\usepackage[pagenumbers]{paper}

\usepackage{graphicx}
\usepackage{amsmath}
\usepackage{amssymb}
\usepackage{booktabs}
\usepackage{microtype}
\usepackage{xcolor}
\usepackage{pifont}
\usepackage{enumitem}

\definecolor{linkblue}{rgb}{0.21,0.49,0.74}
\usepackage[pagebackref,breaklinks,colorlinks,allcolors=linkblue]{hyperref}

\def\confName{}
\def\confYear{}

\definecolor{ctext}{HTML}{C2610C}
\definecolor{cimg}{HTML}{0F766E}
\definecolor{cboth}{HTML}{1D4ED8}
\newcommand{\vtext}[1]{\textcolor{ctext}{#1}}
\newcommand{\vimg}[1]{\textcolor{cimg}{#1}}
\newcommand{\vboth}[1]{\textcolor{cboth}{#1}}

\newcommand{\myparagraph}[1]{\par\vspace{2pt plus 4pt minus 1pt}\noindent\textbf{#1}}

\newcommand{\ours}{GutterNet}
\newcommand{\iyyer}{Iyyer~\etal~(2017)~\cite{iyyer2017gutter}}
\newcommand{\balTauFive}{\ensuremath{0.724}}
\newcommand{\balTauOneTwenty}{\ensuremath{0.377}}
\newcommand{\cpapBalloon}{\ensuremath{0.690}}
\newcommand{\cpapImage}{\ensuremath{0.469}}
\newcommand{\cpapJoint}{\ensuremath{0.690}}
\newcommand{\cpapJointSd}{\ensuremath{0.004}}
\newcommand{\cpapPanel}{\ensuremath{0.711}}
\newcommand{\cpapPretrainGain}{\ensuremath{+0.26}}
\newcommand{\cpapZeroAR}{\ensuremath{0.457}}
\newcommand{\cpapZeroBalloon}{\ensuremath{0.616}}
\newcommand{\forgetCpap}{\ensuremath{0.334}}
\newcommand{\forgetJoint}{\ensuremath{0.379}}
\newcommand{\forgetVfour}{\ensuremath{0.379}}
\newcommand{\kgCells}{36}
\newcommand{\kgFiveHi}{\ensuremath{0.983}}
\newcommand{\kgFiveLo}{\ensuremath{0.869}}
\newcommand{\kgWindows}{2{,}002}
\newcommand{\longGNTwoFiftySix}{\ensuremath{0.248}}
\newcommand{\longPDTwoFiftySix}{\ensuremath{0.195}}
\newcommand{\modFusedOT}{\ensuremath{0.377}}
\newcommand{\modImageOT}{\ensuremath{0.302}}
\newcommand{\modTextOT}{\ensuremath{0.174}}
\newcommand{\nfAPFar}{\ensuremath{0.40}}
\newcommand{\nfAPNear}{\ensuremath{0.17}}
\newcommand{\nfAPSucc}{17\%}
\newcommand{\nfARSucc}{26\%}
\newcommand{\nfGNFar}{\ensuremath{0.41}}
\newcommand{\nfGNNear}{\ensuremath{0.23}}
\newcommand{\nfGNSucc}{28\%}
\newcommand{\nfRDSucc}{0.8\%}
\usepackage{tikz}
\usetikzlibrary{arrows.meta,positioning,calc,fit,backgrounds,decorations.pathreplacing,shapes.misc}
\usepackage{pgfplots}
\pgfplotsset{compat=1.18}
\usepackage{subcaption}
\definecolor{cOurs}{HTML}{2A78D6}
\definecolor{cPtr}{HTML}{1BAF7A}
\definecolor{cPrec}{HTML}{C2418B}
\definecolor{cOff}{HTML}{EB6834}
\definecolor{cSlot}{HTML}{7A5C00}
\definecolor{cNN}{HTML}{8C8A85}
\definecolor{cQwen}{HTML}{3D3A35}
\definecolor{cInk}{HTML}{1F2328}
\definecolor{cMuted}{HTML}{5B6068}
\definecolor{cFaint}{HTML}{D9DCE1}
\tikzset{method tag/.style={rounded corners=2pt, fill=white, draw=black!45, line width=0.3pt, text=black,
                            font=\scriptsize, inner xsep=2.6pt, inner ysep=1.3pt}}
\usepackage{algorithm}
\usepackage{algpseudocode}
\makeatletter
\renewcommand\fs@ruled{\def\@fs@cfont{\bfseries}\let\@fs@capt\floatc@ruled
  \def\@fs@pre{\color{black}\hrule height.8pt depth0pt \kern2pt}%
  \def\@fs@post{\color{black}\kern2pt\hrule\relax}%
  \def\@fs@mid{\color{black}\kern2pt\hrule\kern2pt}%
  \let\@fs@iftopcapt\iftrue}
\newcommand{\tzTitleGap}{17.5pt}\newcommand{\tzAuthorGap}{21.5pt}
\patchcmd{\@maketitle}{\vspace*{24pt}}{\vspace*{\tzTitleGap}}{}{\errmessage{title gap patch failed}}
\patchcmd{\@maketitle}{\vspace*{12pt}}{\vspace*{\tzAuthorGap}}{}{\errmessage{author gap patch failed}}
\newcommand{\tzAbstractGap}{6.9pt}
\patchcmd{\abstract}{\vspace*{12pt}}{\vspace*{\tzAbstractGap}}{}{\errmessage{abstract gap patch failed}}
\newcommand{\tzAbstractEnd}{0pt}
\patchcmd{\endabstract}{\vspace*{12pt}}{\vspace*{\tzAbstractEnd}}{}{\errmessage{abstract end patch failed}}
\newcommand{\corrfootnote}[1]{{\renewcommand{\thefootnote}{\fnsymbol{footnote}}\long\def\@makefntext##1{\noindent\@makefnmark\,##1}\footnotetext[2]{#1}}}
\makeatother

\title{Cloze-Minded: Comics Beyond the Gutter}
\vspace{-10pt}%
\author{
Ioannis Siglidis$^{\dagger}$\\[4pt]%
Pioneer Centre for AI,\;University of Copenhagen
\vspace{-10pt}%
}

\begin{document}
\twocolumn[{%
\renewcommand\twocolumn[1][]{#1}%
\vspace*{-10pt}%
\maketitle
\begin{center}
  \captionsetup{type=figure}
  \vspace{-6pt}%
  \raisebox{-0.00000pt}{\includegraphics[trim=20 20 20 20]{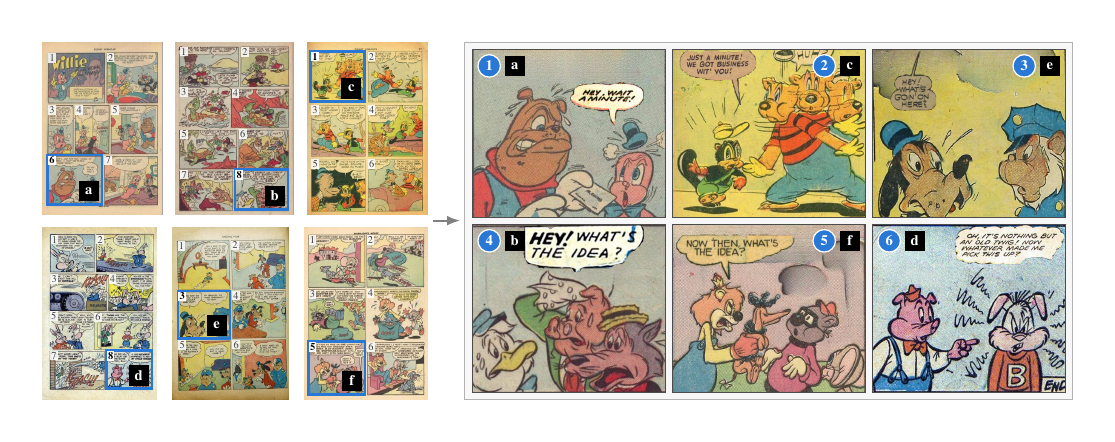}}%
  \captionof{figure}{\textbf{Comics beyond the gutter.} Given a narrative prior, one can combine different pages of images and text. Left: Starting from a public-domain book (a), we retrieve the chain of its 5 nearest neighbors in other public-domain books. Right: We repeat this process for random text balloons and ask our prior, \ours{}, to assign images in relation to the sequence. \textcolor{cOurs}{Blue} signifies the inferred order, while \textbf{black} the one of nearest neighbors, shown on the left. Notice how the end panel (with a ``The END'' transcription) is correctly placed at the end.}
  \label{fig:teaser}

\end{center}%
\vspace{6pt}%
}]
\corrfootnote{Corresponding author: {\tt ioannis.siglidis@di.ku.dk}}

\begin{abstract}
\looseness=-1 Given a sequence of elements of images or text, this work investigates what is the best way of learning a prior for sequencing them as narrative. Motivated by the concept of closure (McCloud 1993~\cite{mccloud1993understanding}), we focus on comics, where an ordering task recovers the original order of shuffled panel images or text balloons, and a sequence filling task involves finding the missing element in a sequence from a set of candidates. Our work generalizes both tasks into order completion and studies five different approaches to solve this. Our key finding is that a method that learns insertion, that is, whether to insert an element in the gutter of two nearby elements, works best or on par with the best in almost every setting and is more flexible than all four previous approaches across modalities, and at varying sequence lengths across all tasks on COMICS~\cite{iyyer2017gutter}, and matches Qwen2.5-VL-7B fine-tuned on an additional sequence filling benchmark called ComicsPAP~\cite{vivoli2025comicspap} using only 20M parameters. Our approach, GutterNet, can further compose a comic sequence that doesn't exist from existing ones and perform search whose results are sequenced as a narrative.\\
Project Page: \url{https://gutternet.github.io}

\end{abstract}

\section{Introduction}
\label{sec:intro}
\begin{figure*}[t]
  \centering
  \tikzset{
  apx/.style={x=1mm, y=1mm, line width=0.5pt, font=\scriptsize, baseline=(current bounding box.south)},
  apx tile/.style={draw=cInk, fill=white, rounded corners=0.5pt, minimum size=3.4mm, inner sep=0pt},
  apx free/.style={apx tile, draw=cMuted, fill=cFaint},
  apx slot/.style={apx tile, draw=cMuted, densely dashed, fill=none, text=cMuted},
  apx arrow/.style={-{Latex[length=1.4mm,width=1.1mm]}, line width=0.6pt, draw=cInk},
  apx faint/.style={-{Latex[length=1.1mm,width=0.9mm]}, line width=0.35pt, draw=cMuted!80},
}%
\captionsetup[subfigure]{justification=centering}%
\begin{subfigure}[t]{0.19\textwidth}\centering
\begin{tikzpicture}[apx]
  \useasboundingbox (0,0) rectangle (31.5,15);
  \foreach \y/\a/\b/\ok in {12.6/2/4/1, 7.6/4/1/0, 2.6/1/3/1} {
    \node[apx free] at (2.6,\y) {\a};
    \node[font=\scriptsize] at (6.4,\y) {$\prec$};
    \node[apx free] at (10.2,\y) {\b};
    \node[font=\scriptsize] at (14,\y) {\ifnum\ok=1 $\checkmark$\else $\times$\fi};
  }
  \draw[apx arrow] (16.4,7.6) -- (20.2,7.6);
  \foreach \k/\w in {1/3, 2/2, 3/1, 4/0} {
    \node[apx tile] at (24.4,{16.9-3.8*\k}) {\k};
    \node[text=cMuted, font=\tiny, anchor=west] at (26.6,{16.9-3.8*\k}) {\w};
  }
\end{tikzpicture}\\[2pt]
{\footnotesize\makebox[\linewidth][c]{${-}\sum\limits_{i\prec j}\log\sigma\big(f_\theta(X)_{ij}\big)$}}
\caption{Pairwise order~\cite{prabhumoye2020btsort}}
\label{fig:approaches:order}
\end{subfigure}\hfill
\begin{subfigure}[t]{0.19\textwidth}\centering
\begin{tikzpicture}[apx, dim/.style={{Bar[width=1.3mm]Latex[length=0.9mm,width=0.9mm]}-{Latex[length=0.9mm,width=0.9mm]Bar[width=1.3mm]}, line width=0.45pt, draw=cInk}]
  \useasboundingbox (0,0) rectangle (31.5,15);
  \draw[cMuted] (1.5,3) -- (30,3);
  \foreach \k/\x in {1/3, 2/11, 3/18, 4/28.5} \node[apx free] at (\x,3) {\k};
  \foreach \a/\b/\l in {3/11/12, 11/18/23, 18/28.5/34} {
    \draw[dim] (\a,8) -- (\b,8);
    \node[font=\tiny, inner sep=0.5pt] at ({(\a+\b)/2},9.6) {$\Delta_{\l}$};
  }
  \draw[dim] (3,12.4) -- (28.5,12.4);
  \node[font=\tiny, fill=white, inner sep=0.6pt] at (15.75,12.4) {$\Delta_{14}$};
\end{tikzpicture}\\[2pt]
{\footnotesize\makebox[\linewidth][c]{$\sum\limits_{i<j}w_{ij}\lvert f_\theta(X)_{ij}{-}\Delta_{ij}\rvert$}}
\caption{Pairwise distance~\cite{jiang2011hodgerank}}
\label{fig:approaches:dist}
\end{subfigure}\hfill
\begin{subfigure}[t]{0.19\textwidth}\centering
\begin{tikzpicture}[apx]
  \useasboundingbox (0,0) rectangle (31.5,15);
  \foreach \k/\x in {1/4, 2/8.4, 3/12.8} \node[apx tile] at (\x,11) {\k};
  \node[apx slot] (q) at (17.2,11) {?};
  \draw[apx faint] (2.3,7.4) -- (15,7.4);
  \node[apx free] (c) at (17.2,3) {4};
  \node[apx free] at (21.6,3) {6};
  \node[apx free] at (26,3) {5};
  \draw[apx arrow] (c) -- (q);
\end{tikzpicture}\\[2pt]
{\footnotesize\makebox[\linewidth][c]{${-}\sum\limits_{t}\log f_\theta(Y_t{\mid}X_{<t})$}}
\caption{Autoregressive~\cite{vinyals2015pointer,cui2018attordernet}}
\label{fig:approaches:ar}
\end{subfigure}\hfill
\begin{subfigure}[t]{0.19\textwidth}\centering
\begin{tikzpicture}[apx]
  \useasboundingbox (0,0) rectangle (31.5,15);
  \foreach \s in {1,...,5} \node[cMuted, font=\tiny] at ({-2+6*\s},14.4) {\s};
  \foreach \s in {1,3,5} \node[apx slot] (s\s) at ({-2+6*\s},11) {};
  \node[apx tile] at (10,11) {2};
  \node[apx tile] at (22,11) {4};
  \node[apx free] at (9,3) {1};
  \node[apx free] (m) at (16,3) {3};
  \node[apx free] at (23,3) {5};
  \draw[apx faint] (m) -- (s1);
  \draw[apx faint] (m) -- (s5);
  \draw[apx arrow] (m) -- (s3);
\end{tikzpicture}\\[2pt]
{\footnotesize\makebox[\linewidth][c]{${-}\sum\limits_{x\in R}\log f_\theta(Y[x]{\mid}x,P)$}}
\caption{Absolute position~\cite{mena2018sinkhorn,ghazvininejad2019maskpredict}}
\label{fig:approaches:pos}
\end{subfigure}\hfill
\begin{subfigure}[t]{0.19\textwidth}\centering
\begin{tikzpicture}[apx]
  \useasboundingbox (0,0) rectangle (31.5,15);
  \foreach \x in {2.8,19.75,28.2} \fill[cFaint] ({\x-0.45},8.8) rectangle ({\x+0.45},13.2);   %
  \fill[cInk] (10.8,8.8) rectangle (11.7,13.2);                                          %
  \foreach \k/\x in {1/7, 4/15.5, 6/24} \node[apx tile] at (\x,11) {\k};
  \node[apx free] (u) at (11.25,3) {3};
  \foreach \x in {2.8,19.75,28.2} \draw[apx faint] (u) -- (\x,8.4);
  \draw[apx arrow] (u) -- (11.25,8.4);
\end{tikzpicture}\\[2pt]
{\footnotesize\makebox[\linewidth][c]{${-}\sum\limits_{u\in R}\log f_\theta(g^{*}_u{\mid}u,P)$}}
\caption{Insertion (\textbf{ours})}
\label{fig:approaches:ins}
\end{subfigure}%
  \caption{\textbf{Five ways to order.} Each panel shows the question an approach asks and, below it, its training loss $\mathcal{L}$. See \cref{sec:twofamilies} for details.
}
  \label{fig:approaches}
\vspace{-8pt}
\end{figure*}

According to the media theorist Lev Manovich~\cite{manovich1999database}, modern media narratives are less a traditional sequence of elements than the outputs of computational interfaces like search over a database. These ``new narratives'' appear different from traditional ones because search simply retrieves a sequence of top-ranking elements for a query. Instead, traditional narrative sequences are less a low-dimensional manifold than a trajectory into a world. In their paper World Models~\cite{ha2018world}, Ha \& Schmidhuber (2018) use as a metaphor for a world that of comics (Fig. 1). They cite the comics historian Scott McCloud~\cite{mccloud1993understanding}, for whom a comic book, to function as a multimodal narrative, requires that the reader can produce what he calls \textit{closure}: reconstruct a consistent interpretation of what happens between disjoint frames, or, as he calls it, across the \textit{gutter}. Assuming that comics contain a narrative signal, by treating comics as big data~\citep{manouach2024bigdata}, one could wonder whether a model trained to reproduce these sequences of texts and images can learn to produce closure. Learning this narrative prior would allow us to reconstruct a comic sequence that doesn't exist (see Fig.~\ref{fig:teaser}) or even give ordinary search results a narrative (see \cref{fig:narrative_search}).
\newpage%

Previous work from Iyyer~\etal 2017~\cite{iyyer2017gutter} built on the idea of closure to show that comics are truly multimodal: predicting the next panel in a sequence of 4 elements, a task called \emph{cloze}, benefits heavily from having both text and image. Given that our focus is closure itself, what we would want to focus on is finding an architecture that can perform well in two tasks, namely sequence ordering and filling. There have been many approaches to neural ordering~\cite{vinyals2015pointer,cui2018attordernet,prabhumoye2020btsort,mena2018sinkhorn,shi2024overview}, but in comics it is mainly addressed as visual question answering for vision-language models (VLMs)~\cite{gan-etal-2026-comicvqa}. Sequence filling also exists as a comics task, again for VLMs~\cite{vivoli2025comicspap,gan-etal-2026-comicvqa}. Both test small sequences of 4 to 5 elements only. In this work, we design a system that performs well on both tasks, identifying what makes it work. Our key discovery is that, among a set of four other approaches (\cref{sec:twofamilies}), repurposing an insertion method, initially made for generative modeling~\cite{stern2019insertion,chan2019kermit,gu2019insertion}, which learns to place a new element across the gutters of existing elements, outperforms all other ordering approaches of the literature on both tasks, at growing sequence lengths of up to 128 elements. As a tribute to Scott McCloud, we call our model \ours{}.
\section{Related Work}
\label{sec:related}
\myparagraph{Ordering as a task.}
Learning to order predates neural networks~\cite{cohen1999order,lapata2003probabilistic,jiang2011hodgerank}, with the first neural method being pointer networks~\cite{vinyals2015pointer,gong2016endtoend}, which later developed into attention-based~\cite{cui2018attordernet}, graph-based~\cite{yin2020segraph} and BERT-based~\cite{cui2020berson} encoders, pairwise classifiers~\cite{prabhumoye2020btsort}, soft permutations~\cite{mena2018sinkhorn} and differentiable sorting~\cite{grover2019neuralsort,petersen2021diffsort}. In our work, we analyze the way these infer order and connect it to scale while also proposing a newer method (\Cref{sec:twofamilies}).
Sequences of images have also been studied in visual storytelling by learning to sort shuffled image--caption pairs back into stories~\cite{agrawal2016sortstory,huang2016vist}, and in film editing by ordering shots~\cite{li2025sso} or selecting the next shot autoregressively from raw footage~\cite{sandoval2026filmgpt}. Ordering has also played an important role in self-supervised video learning, using the order of frames as a proxy task for learning strong representations~\cite{misra2016shuffle,lee2017sorting,fernando2017o3n}. These, too, order three to six elements. \cref{sec:twofamilies} groups the methods above by their ordering approach, pairwise, autoregressive or absolute, and \cref{sec:results} compares them on the same features, data and evaluation.
\myparagraph{Comics as a task.} Comics pipelines detect panels, balloons and speakers~\cite{sachdeva2024magi,vivoli2024comix,rigaud2015balloon,matsui2017manga109}.
Reading order, as posed in document analysis~\cite{wang2021layoutreader} and in comics pipelines~\cite{sachdeva2024magi,vivoli2024comix}, is a different task from ours: it is answered almost completely by page geometry, and our ordering targets are derived from that geometry (\cref{sec:data}), so consuming it would be circular. Our work is closer to \cite{iyyer2017gutter}, who framed comics understanding around \emph{closure}, the reader's inference across the gutter between panels~\cite{mccloud1993understanding}, and released the COMICS corpus of around 1.2M panels and 2.5M text boxes from public-domain Golden Age books. \iyyer{} operationalized closure as cloze: given a small ($<5$) set of preceding panels, choose the correct next text box or the correct next panel (or a coherent character assignment). ComicsPAP~\cite{vivoli2025comicspap} operationalizes closure as a filling task, where VLMs~\cite{bai2025qwen25vl} reach $0.69$ once fine-tuned (\cref{sec:results}). Closer to us, ComicVQA~\cite{gan-etal-2026-comicvqa} asks VLMs both to pick a missing panel and to sort shuffled ones, but as two separate tasks on 4 to 5 panels. To the best of our knowledge, we are the first to group both tasks of ordering and sequence filling as one, which we call order completion, and propose a new method that has the best performance on both, from small (5 elements) to large (128 elements) sequences of comics.

\vspace{-4pt}
\section{Order Completion}
\label{sec:method}

\subsection{Problem formulation}
\label{sec:problem}
Let $X=\{x_1,\dots,x_{t},\dots,x_N\}$ be a set of elements (balloons or panels) with a hidden (reading) order $Y$. We use $Y[x]$ to denote the location of element $x$, and $Y_t$ to denote the ground-truth element at position $t$. A partial order reveals a subset $P\subseteq X$ in its true relative order; its $|P|{+}1$ gutters are the gaps before, between and after the revealed elements. Elements can be revealed either as a prefix of a sequence or as a random subset. Order completion is then defined as the task of inserting the remaining elements $R\equiv X\setminus P$ into the gaps, or, in our case, the gutters, where they belong. The gaps can be hidden or provided. During completion, the input is a set of candidates $K\supseteq R$, whose other $|K|-|R|$ elements are distractors. Ordering and sequence filling can be formalized as the two ends of order completion. For ordering: $|P|{=}1$ and $K=R$. For sequence filling: $|R|=1$ and $R\subset K$, with a random subset revealed. Cloze is like sequence filling but always with the prefix revealed. To interpolate between the two tasks, we define the reveal ratio $\rho=|P|/N$, where $\rho \rightarrow 0$ is ordering and $\rho \rightarrow 1$ is filling.
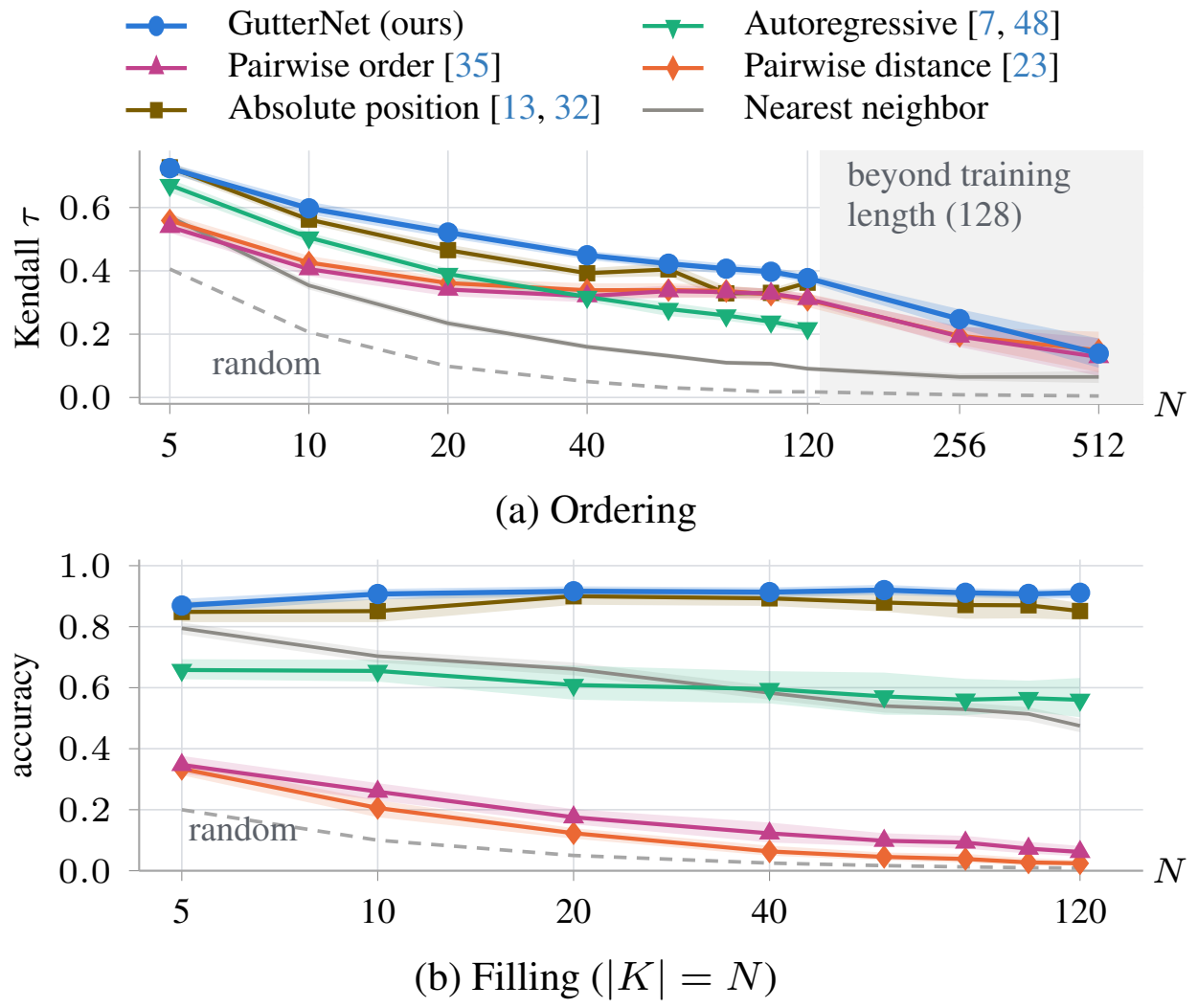
\begin{figure}[t]
  \centering
  \pgfplotsset{
  sc axis/.style={
    scale only axis, minor xtick={},
    axis x line*=bottom, axis y line*=left, axis line style={black!35},
    tick style={black!45}, major tick length=2pt, tick align=outside,
    grid=major, grid style={cFaint, line width=0.3pt},
    tick label style={font=\scriptsize}, label style={font=\scriptsize},
    xlabel style={at={(axis description cs:1,0)}, anchor=west, inner sep=1.5pt}, ylabel style={yshift=-3pt},
    unbounded coords=jump, clip=false,
    yticklabel style={/pgf/number format/.cd, fixed, fixed zerofill, precision=1},
  },
  sc ours/.style={cOurs, line width=1pt, mark=*, mark size=1.5pt},
  sc ci/.style={draw=none, fill opacity=0.16, forget plot},
  sc ptr/.style={cPtr, line width=0.8pt, mark=triangle*, mark size=1.6pt, mark options={rotate=180}},
  sc prec/.style={cPrec, line width=0.8pt, mark=triangle*, mark size=1.6pt},
  sc off/.style={cOff, line width=0.8pt, mark=diamond*, mark size=1.7pt},
  sc slot/.style={cSlot, line width=0.8pt, mark=square*, mark size=1.2pt},
  sc nn/.style={cNN, line width=0.7pt, mark=none},
  sc rnd/.style={black!35, line width=0.7pt, dash pattern=on 2.5pt off 2pt, mark=none},
}
\centering
\begin{tikzpicture}
  \begin{axis}[hide axis, scale only axis, width=1pt, height=1pt, xmin=0, xmax=1, ymin=0, ymax=1,
      legend cell align=left, legend columns=2,
      legend style={draw=none, fill=none, font=\scriptsize, at={(0.5,1)}, anchor=north,
                    inner sep=0pt, row sep=-1.2pt, column sep=6pt, nodes={inner sep=1.6pt}},
      legend image post style={xscale=0.7}]
    \addlegendimage{sc ours}\addlegendentry{\ours{} (ours)}
    \addlegendimage{sc ptr}\addlegendentry{Autoregressive~\cite{vinyals2015pointer,cui2018attordernet}}
    \addlegendimage{sc prec}\addlegendentry{Pairwise order~\cite{prabhumoye2020btsort}}
    \addlegendimage{sc off}\addlegendentry{Pairwise distance~\cite{jiang2011hodgerank}}
    \addlegendimage{sc slot}\addlegendentry{Absolute position~\cite{mena2018sinkhorn,ghazvininejad2019maskpredict}}
    \addlegendimage{sc nn}\addlegendentry{Nearest neighbor}
  \end{axis}
\end{tikzpicture}

\vspace{2pt}
\begin{subfigure}{\linewidth}
  \centering
  \begin{tikzpicture}
    \begin{axis}[sc axis, xmode=log, log basis x=10, width=\linewidth-1.4cm, height=1.75cm,
        xmin=4.3, xmax=640, ymin=-0.02, ymax=0.78, ytick={0,0.2,0.4,0.6},
        xtick={5,10,20,40,120,256,512}, xticklabels={5,10,20,40,120,256,512},
        xlabel={$N$}, ylabel={Kendall $\tau$}]
      \addplot[draw=none, fill=black!5, forget plot] coordinates {(128,-0.02) (640,-0.02) (640,0.78) (128,0.78)} -- cycle;
      \node[anchor=north west, font=\scriptsize, text=cMuted, align=left, inner sep=1pt]
        at (axis cs:142,0.765) {beyond training\\length (128)};
      \addplot[sc ci, fill=cNN]   table[x=N, y=y] {figs/scaling_balloons/order_nn_ci.dat} -- cycle;
      \addplot[sc ci, fill=cSlot] table[x=N, y=y] {figs/scaling_balloons/order_maskorder_ci.dat} -- cycle;
      \addplot[sc ci, fill=cOff]  table[x=N, y=y] {figs/scaling_balloons/order_deltaorder_ci.dat} -- cycle;
      \addplot[sc ci, fill=cPrec] table[x=N, y=y] {figs/scaling_balloons/order_pairnet_ci.dat} -- cycle;
      \addplot[sc ci, fill=cPtr]  table[x=N, y=y] {figs/scaling_balloons/order_pointer_ci.dat} -- cycle;
      \addplot[sc ci, fill=cOurs, fill opacity=0.22] table[x=N, y=y] {figs/scaling_balloons/order_ours_ci.dat} -- cycle;
      \addplot[sc rnd]  table[x=N, y=tau] {figs/scaling_balloons/order_random.dat};
      \node[anchor=north west, font=\scriptsize, text=cMuted, inner sep=1pt] at (axis cs:6,0.17) {random};   %
      \addplot[sc nn]   table[x=N, y=tau] {figs/scaling_balloons/order_nn.dat};
      \addplot[sc slot] table[x=N, y=tau] {figs/scaling_balloons/order_maskorder.dat};
      \addplot[sc off]  table[x=N, y=tau] {figs/scaling_balloons/order_deltaorder.dat};
      \addplot[sc prec] table[x=N, y=tau] {figs/scaling_balloons/order_pairnet.dat};
      \addplot[sc ptr]  table[x=N, y=tau] {figs/scaling_balloons/order_pointer.dat};
      \addplot[sc ours] table[x=N, y=mean] {figs/scaling_balloons/order_ours.dat};
    \end{axis}
  \end{tikzpicture}
  \caption{Ordering}
\end{subfigure}

\vspace{-1pt}
\begin{subfigure}{\linewidth}
  \centering
  \begin{tikzpicture}
    \begin{axis}[sc axis, xmode=log, log basis x=10, width=\linewidth-1.4cm, height=2.15cm,
        xmin=4.3, xmax=150, ymin=0, ymax=1.02, ytick={0,0.2,0.4,0.6,0.8,1},
        xtick={5,10,20,40,120}, xticklabels={5,10,20,40,120},
        xlabel={$N$}, ylabel={accuracy}]
      \addplot[sc ci, fill=cNN]   table[x=N, y=y] {figs/scaling_balloons/cloze_nn_ci.dat} -- cycle;
      \addplot[sc ci, fill=cSlot] table[x=N, y=y] {figs/scaling_balloons/cloze_maskorder_ci.dat} -- cycle;
      \addplot[sc ci, fill=cOff]  table[x=N, y=y] {figs/scaling_balloons/cloze_deltaorder_ci.dat} -- cycle;
      \addplot[sc ci, fill=cPrec] table[x=N, y=y] {figs/scaling_balloons/cloze_pairnet_ci.dat} -- cycle;
      \addplot[sc ci, fill=cPtr]  table[x=N, y=y] {figs/scaling_balloons/cloze_pointer_ci.dat} -- cycle;
      \addplot[sc ci, fill=cOurs, fill opacity=0.22] table[x=N, y=y] {figs/scaling_balloons/cloze_ours_ci.dat} -- cycle;
      \addplot[sc rnd] table[x=N, y=acc] {figs/scaling_balloons/cloze_chance.dat}   %
        node[pos=0, anchor=north west, font=\scriptsize, text=cMuted, inner sep=1pt] {random};
      \addplot[sc nn]   table[x=N, y=acc] {figs/scaling_balloons/cloze_nn.dat};
      \addplot[sc slot] table[x=N, y=acc] {figs/scaling_balloons/cloze_maskorder.dat};
      \addplot[sc off]  table[x=N, y=acc] {figs/scaling_balloons/cloze_deltaorder.dat};
      \addplot[sc prec] table[x=N, y=acc] {figs/scaling_balloons/cloze_pairnet.dat};
      \addplot[sc ptr]  table[x=N, y=acc] {figs/scaling_balloons/cloze_pointer.dat};
      \addplot[sc ours] table[x=N, y=mean] {figs/scaling_balloons/cloze_ours.dat};
    \end{axis}
  \end{tikzpicture}
    \caption{Filling ($|K|=N$)}
\end{subfigure}%
  \caption{\textbf{Performance on COMICS (multimodal)}. (a) \textbf{Ordering}, trained up to $128$ and evaluated up to $N{=}512$. (b) \textbf{Filling}, with $|K|{=}N$ candidates, with the missing balloon and $|K|{-}1$ distractors coming from the same book, outside the window. Every  baseline is the mean of three training seeds (bands: 95\% intervals).}
  \label{fig:scaling_balloons}
\vspace{-16pt}
\end{figure}

\subsection{Five ways to order}
\label{sec:twofamilies}
From the literature, we identified five ways of approaching order completion (\cref{fig:approaches}), whose training and inference for both ordering and filling we discuss in this section. Each method is defined as a network $f_\theta(X, K)$ with parameters $\theta$, trained to minimize a loss $\mathcal{L}(\theta)(X, Y)$ over reading order.

\myparagraph{(a) Pairwise order.} The oldest approach we identified, Cohen~\etal~\cite{cohen1999order}, which also appears in a more recent paper~\cite{prabhumoye2020btsort}, finds pairwise preferences and then searches for the order that agrees with them best. Using a function giving classification logits $f_\theta(X)$ for one element preceding another, we train by binary cross-entropy on the true order of every pair:
\begin{equation}
\mathcal{L}(X, Y)=-\sum_{i\prec j \in Y}\log\sigma\big(f_\theta(X)_{ij}\big).
\end{equation}
For ordering, each element $i$ is scored by the number of pairs it is expected to win, $\sum_{j}\sigma\big(f_\theta(X)_{ij}\big)$, the elements are sorted by this score, and the first element is selected. For filling, a candidate $k$ is scored by how well it follows the elements before the gap and precedes those after it, $\sum_{i}\log\sigma\big(f_\theta(X)_{ik}\big)+\sum_{j}\log\sigma\big(f_\theta(X)_{kj}\big)$, with $i$ being the elements before the gap and $j$ after it.
\begin{figure}[t]
  \centering
  \input{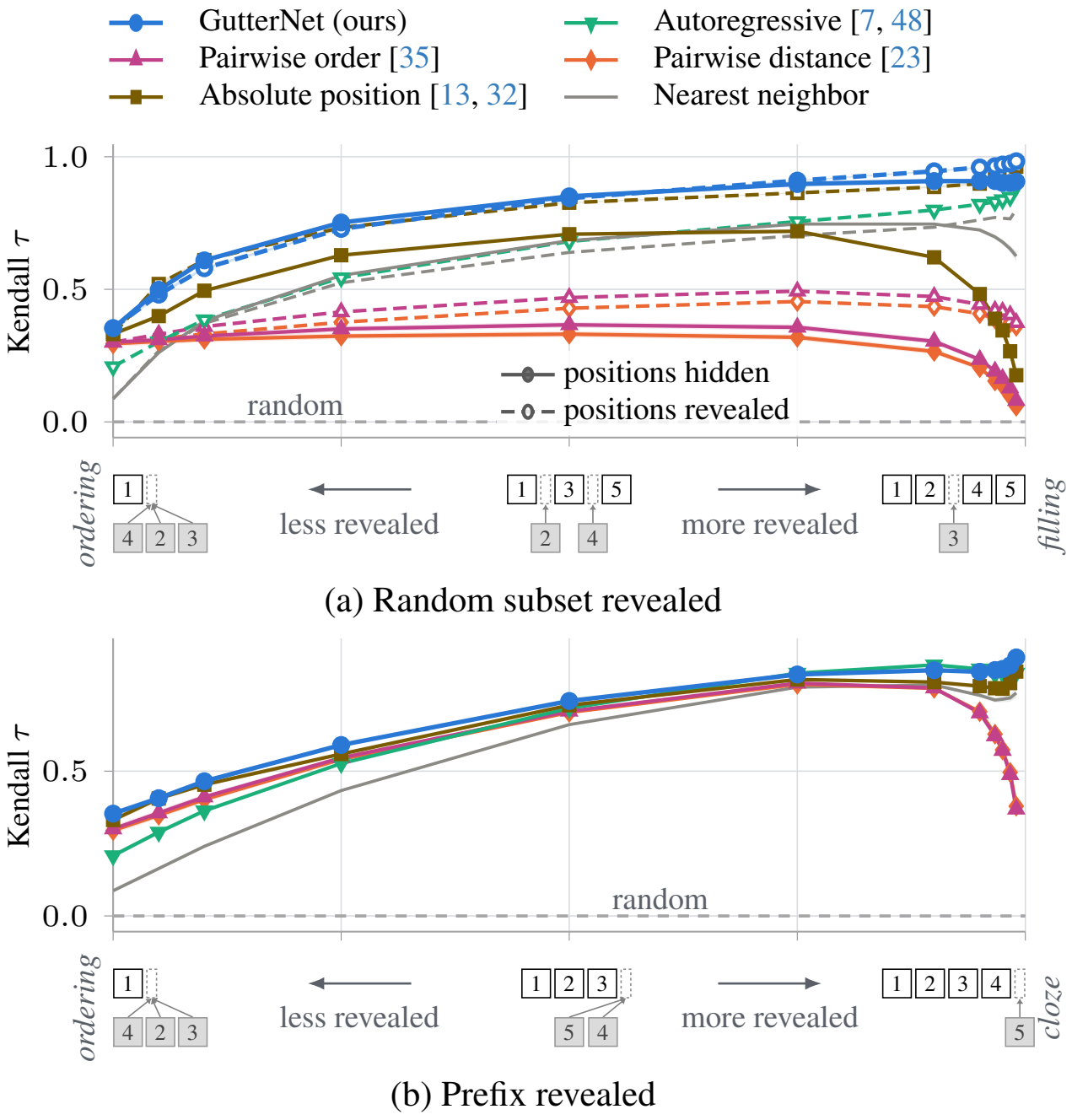}%
  \caption{\textbf{From ordering to filling.} Interpolating between tasks for windows of $N{=}120$ balloons, from ordering ($|P|{=}1$) to filling ($|R|{=}1$) with four distractors as candidates at every $\rho$ ($|K|{=}|R|{+}4$). When the line is dashed in the top figure, the ground-truth insertion locations are provided. See text for details.}
  \label{fig:reveal_ratio}
\vspace{-16pt}
\end{figure}

\begin{figure*}[t]
  \centering
  \raisebox{-0.00000pt}{\includegraphics[trim=20 20 20 20]{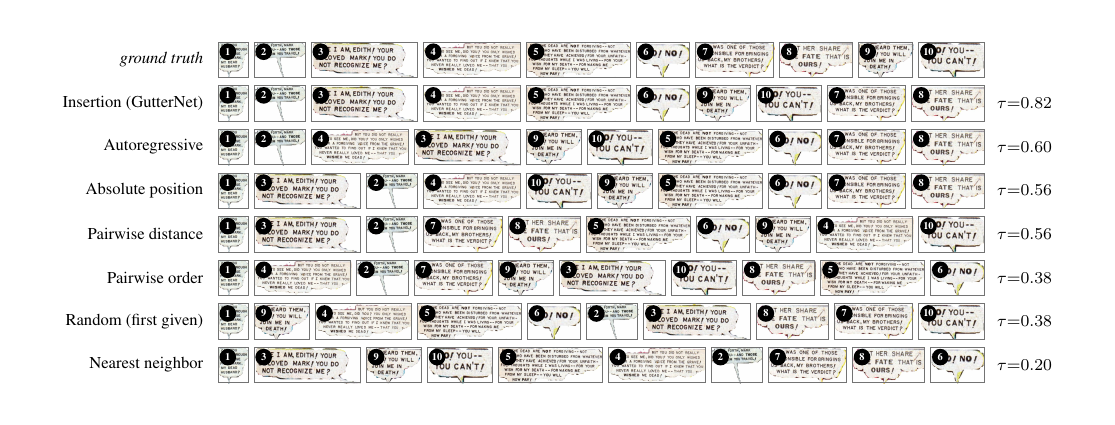}}%
  \caption{\textbf{Ordering the same balloons with different methods.} Ten consecutive balloons from the held-out book \emph{The Beyond} (Jim McLaughlin, 1952). The top line consists of the ground-truth order, below which we rank each method's order by $\tau$.}
  \label{fig:generated_compare}
\vspace{-16pt}
\end{figure*}

\myparagraph{(b) Pairwise distance.} Instead of predicting binary precedence, one can use distances. HodgeRank (2011)~\cite{jiang2011hodgerank} uses a pairwise-distance model to regress the offset between the positions of every pair of an order, normalized by $N$, and recovers their absolute position in a sequence as the least-squares fit to all predicted offsets, given the first element. To learn this regressor, we use:
\begin{equation}
\begin{aligned}
\mathcal{L}(X, Y)&=\sum_{i<j} \hat{w}_{ij}\,\big|f_\theta(X)_{ij}-\Delta_{ij}\big|,\quad \hat{w}_{ij}=\frac{\omega_{ij}}{\sum_{k<l}\omega_{kl}},\\
\Delta_{ij}&=\frac{Y[x_i]-Y[x_j]}{N},\quad \omega_{ij}=\frac{1}{1+\Delta_{ij}(N/8)},
\end{aligned}
\end{equation}
where $\hat{w}_{ij}$ weighs nearby pairs more and sums to one over the pairs (pairs of identical text are left out). To perform filling, the revealed elements keep their true positions and only the candidates' positions are solved for, where the one closest to the gap wins. Neither pairwise model can be informed which of its elements are revealed, and a partial order can only be imposed after the network has run, by holding the revealed elements in place when the pairwise scores are turned into an order.

\myparagraph{(c) Autoregressive.} A different yet common approach to ordering asks what comes next in a sequence~\cite{vinyals2015pointer,cui2018attordernet}. This is the ordering counterpart of autoregressive language models~\cite{sutskever2014sequence}. Where a language model predicts the next token by a softmax over its vocabulary, a pointer network~\cite{vinyals2015pointer} instead predicts the next element by performing a softmax over the elements not yet placed. At step $t$, $f_\theta$ reads the elements placed so far $X_{<t}$ and outputs $f_\theta(x_t\mid X_{<t})$, a probability over the elements not yet placed. The network is trained using cross-entropy at every step given the true prefix:
\begin{equation}
\mathcal{L}(X, Y)=-\sum_{t=2}^{N}\log f_\theta\big(Y_t\mid X_{<t}\big).
\end{equation}
To perform ordering, we start from the first given element and we repeatedly append its most probable next element. To perform filling, each candidate is placed into the gap and the completed sequence is scored by its log-likelihood $\sum_t\log f_\theta\big(x_t\mid X_{<t}\big)$, the probability of each true next element given the true prefix, where the highest wins.

\myparagraph{(d) Absolute position.} Given a set of fixed locations, another set of approaches~\cite{mena2018sinkhorn,ghazvininejad2019maskpredict} tries to map each element in a sequence to its correct location $Y$. Sinkhorn networks~\cite{mena2018sinkhorn} are part of this family, scoring every element against every position and normalizing the scores into a soft permutation, yet, as with both methods (a) and (b), the mask information can't be provided at input. Inspired by masked language models like BERT~\cite{devlin2019bert}
and Mask-Predict~\cite{ghazvininejad2019maskpredict}, we design a masked model of positions, where the elements are known and their slots are masked. During training, for a window of $N\le128$ elements, we draw a reveal ratio $\rho\sim\mathcal{U}(0,1)$ and reveal each element independently with probability $\rho$, forming $P$. Then, for every masked element, we optimize by cross-entropy on its true slot:
\begin{equation}
\mathcal{L}(X,Y)=-\sum_{x\in R}\log f_\theta\big(Y[x]\mid x,P\big).
\end{equation}
Assignment happens in iterative passes of $\lceil N/8\rceil$ elements, so to order a full sequence of 128 elements, one has to repeat this process 8 times. For filling, only the gap's slot is masked, where we attempt to place every candidate, and the one that has the highest score gets placed.

\myparagraph{(e) Insertion (ours).} Inspired by the generative Insertion Transformer~\cite{stern2019insertion,gu2019insertion,chan2019kermit}, we propose a complementary approach where, instead of absolute position, we ask where to place an additional element in between existing ones. During training, similar to (d), a random part of a window of $|P|\sim\mathcal{U}\{1,N{-}1\}$ elements is revealed, but only as a sequence and without any slot information. Given this set of revealed elements, we optimize cross-entropy instead on the gutter $g^{*}_x$, the gap of $P$ into which $x$ falls in the true order, and elements that fall in the same gap share it as their target,
\begin{equation}
\mathcal{L}(X,Y)=-\sum_{x\in R}\log f_\theta\big(g^{*}_x\mid x,P\big).
\end{equation}
Similar to absolute position, we also insert elements in passes, 10\% at a time, allowing only one element to be placed in a gutter per pass, the most probable one. Insertion takes a total of $O(\log N)$ passes~\cite{stern2019insertion} (about 40 at $N{=}120$). Filling instead is a single insertion: the candidate that scores highest at the named gutter wins.

\subsection{Architecture}
\label{sec:arch}

To compare all five approaches on par, we keep the same input features, and all five share the same encoder architecture and differ only in their order encodings and in their heads; the autoregressive model (c) requires a pointer decoder to follow its encoder. Combining model \textbf{(e)} with the architecture below is what we call \ours{}.

\myparagraph{Input features.} Each element image $x^{i}$ or text $x^{t}$ is given as input as a fixed unit-normalized feature (denoted as $\hat{}$\;). When using both features, they are concatenated as $\hat{x}_i=[\hat x^{t}_i;\hat x^{i}_i]/\sqrt2\in\mathbb{R}^{2048}$, where $\sqrt2$ makes $\hat x_i$ a unit vector. We use frozen embeddings: BGE~\cite{xiao2023bge} for balloon text and DINOv3 ViT-L/16~\cite{simeoni2025dinov3} for panel images.

\myparagraph{Encoder.} A transformer encoder $f^{\text{pre}}$ (6 pre-norm layers, 8 heads, width 512) reads all elements at once, with bidirectional self-attention, so the order in which the elements are given carries no information. We denote $z_i\equiv f^{\text{pre}}(X)_i\in\mathbb{R}^{d}$, with $d=512$. Including its input projection, the total number of parameters is 20M. The autoregressive model adds a causal decoder, to a total of 46.6M parameters.

\myparagraph{Order encoding.} While methods (a) and (b) don't require order information as their decisions concern pairs, all other methods use order encoding. (c) uses sinusoidal positional encoding~\cite{vaswani2017attention}; (d) uses learned positional embeddings related to slots (1 to 128), and a learned mask tag for the others;
(e) adds to the $k$-th revealed element a learned embedding of its relative rank $(k{-}1)/(|P|{-}1)\in[0,1]$ so that it is adaptive to every length, expanded into Fourier features~\cite{tancik2020fourier}, and to the remaining elements a learned tag.

\myparagraph{Task heads.} Given the transformer output $z$, we adapt the network outputs to different tasks:\\\noindent
\textbf{(a)} $f^{a}_\theta(X) = z_i^{\top}(B-B^{\top})z_j$, with $B\in\mathbb{R}^{d\times d}$ learned.\\\noindent
\textbf{(b)} $f^{b}_\theta(X) =\tanh\big(f^{a}_\theta(X)/\sqrt d\big)$.\\\noindent
\textbf{(c)} $f^{c}_\theta(X)=(W z_i)^{\top}\hat{x}/\sqrt{d}+\alpha\,\hat{x}_i^{\top}\hat{x}$, with $W\in\mathbb{R}^{D\times d}$ and $\alpha$ a trainable scalar.
\\
\textbf{(d)} $f^{d}_\theta(X) = (W z_x)^{\top}e_s/\sqrt d$, with $W$ a trainable matrix and $e_s$ the embedding of the slot.\\\noindent
\textbf{(e)} $f^{e}_\theta(X)=(W z_x)^{\top}g_j/\sqrt d$, the score of inserting element $x$ into gutter $j$, with $g_j=W^{l}z^{l}_{j}+W^{r}z^{r}_{j}+b_g$, where $z^{l}_{j}$ and $z^{r}_{j}$ are the embeddings of the revealed elements before and after gutter $j$, and $W,W^{l},W^{r}\in\mathbb{R}^{d\times d}$ and $b_g\in\mathbb{R}^{d}$ are trainable parameters. Additionally, we learn a start and an end embedding for corner elements.

\begin{figure}[t]
\centering
  \raisebox{-0.00000pt}{\includegraphics[trim=20 20 20 20]{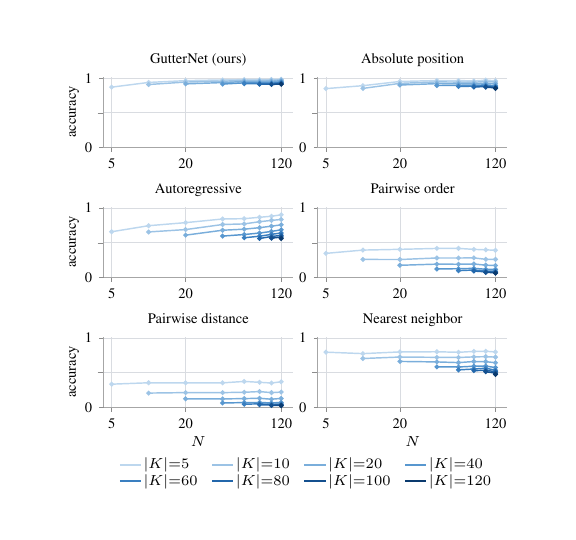}}%
  \caption{\textbf{Filling with growing K (COMICS).} All distractors come from the same book, outside the window, growing with $|K|$.}
  \label{fig:kgrid}
\vspace{-16pt}
\end{figure}
\section{Experiments}
\label{sec:experiments}

This section is organized as follows. We first define the datasets for each task and the evaluation metrics (\cref{sec:data}). Then we compare the five approaches on ordering, filling and, more generally, order completion (\cref{sec:results}). Then we ablate the significance of different input modalities for every method and ablate our design choices for \ours{} (\cref{sec:ablations}). In \cref{sec:applications}, we show how to use our architecture to compose a comic that doesn't exist and propose its potential for narrativized search. We conclude by discussing the limitations of our approach (\cref{sec:limitations}).

\subsection{Datasets and metrics}

\myparagraph{COMICS.} Our ordering data comes from COMICS, the public-domain Golden Age collection released by \iyyer{}. It contains 1.2M panels and 2.5M text boxes extracted automatically, from which only 443 pages were labeled by hand. Similar to ComicVQA~\cite{gan-etal-2026-comicvqa}, we adapt it to our task by annotating COMICS again as both panels and balloons, separating balloons from their panels. We detect balloons and panels with SAM3~\cite{sam3}, transcribe every balloon with HunyuanOCR~\cite{hunyuanocr2025}, and use LaMa inpainting~\cite{suvorov2022lama} to erase it so that no panel image shows balloon text. As BGE~\cite{xiao2023bge} is trained on web text and balloons are short and colloquial, we fine-tune BGE on the original COMICS transcriptions. Our target is the order in which a page is read: panels row by row, top to bottom and left to right within a row, and, within each panel, balloons from top to bottom. No model is provided with coordinates. Our annotation recovers $82.1\%$ of the panels from the hand-labeled pages, while our panel order agrees with the human one at $\tau{=}0.990$, and is exactly right on $94.4\%$ of the pages. Our resulting dataset has 3{,}928 books, 1.77M balloons and 1.17M panels, split 80/10/10 by book into training, validation and test sets.
\label{sec:data}

\begin{figure}[t]
\centering
  \raisebox{-0.00000pt}{\includegraphics[trim=20 20 20 20]{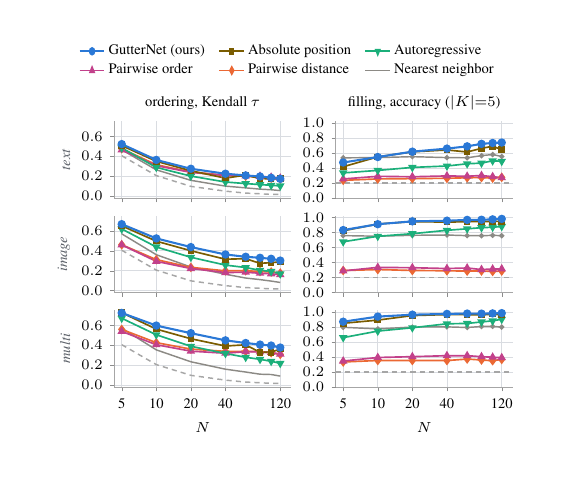}}
  \caption{\textbf{Multimodal ablation (COMICS).} Refer to \cref{sec:ablations}.}
  \label{fig:modalities}
\vspace{-16pt}
\end{figure}

\myparagraph{ComicsPAP.} For filling, we use both COMICS and the ComicsPAP~\cite{vivoli2025comicspap} dataset, which contains sets of five-panel strips ($N{=}5$) with one panel missing, among $|K|{=}5$ candidates with $|K|{-}1{=}4$ distractors. ComicsPAP contains 23{,}604 training and 262 validation questions. To extend this benchmark to text, we transcribe the dialogue of its panels, balloon by balloon, joined per panel since ComicsPAP asks about panels, with the same extraction pipeline as above.

\begin{table}[t]
\vspace*{7pt}
  \centering\small
  \setlength{\tabcolsep}{3.4pt}
  \newcommand{\treeL}{\rule[0.5ex]{0.4pt}{1.6ex}\rule[0.5ex]{0.7em}{0.4pt}\,}%
  \begin{tabular}{lcc}
    \toprule
    \raisebox{-1.3ex}[0pt][0pt]{Method} & \multicolumn{2}{c}{\shortstack{ft. on ComicsPAP~\cite{vivoli2025comicspap}}} \\
    & \ding{55} & \ding{51} \\
    \midrule
    Qwen2.5-VL-7B~\cite{bai2025qwen25vl} & $0.324$ & $0.656$--$0.714$ \\
    Autoregressive & \cpapZeroAR & -- \\
    Nearest neighbor & $0.447$ & -- \\
    \ours{} (\textbf{ours})
    & \cpapZeroBalloon & \cpapJoint{}$\,\pm\,$\cpapJointSd{} \\
    \treeL w/o joint COMICS ordering & & \cpapBalloon \\
    \hspace{1.1em}\treeL w/o balloon pretraining (panels) & & \cpapPanel \\
    \hspace{2.2em}\treeL w/o text (image only) & & \cpapImage \\
    \bottomrule
  \end{tabular}
  \caption{\textbf{Filling performance on ComicsPAP.} Performance improvements are also ablated for \ours{}: its fine-tuned version with one part removed at a time, each step on top of the previous one (we report the mean across three seeds).
  }
  \label{tab:comicspap}
  \vspace{-12pt}
\end{table}
\myparagraph{Tasks} involve image, text and image+text (multi), which uses both modalities. When the granularity is the balloon, image corresponds to the panel image the balloon is part of, and multi repeats images while traversing balloons of the same panel. When the granularity is panels, all balloon text of one panel is merged and the sequence is predicted panel by panel. We evaluate ordering and filling, as well as order completion, both where elements are revealed in sequence order and at random locations.

\myparagraph{Metrics.} To measure ordering performance, we use the Kendall-tau~\cite{kendall1938new} ranking measure against the true order. Kendall's $\tau$ measures the share of correctly ordered pairs minus the share of reversed ones, with $1$ being the correct order and $0$ a random one. For filling, we instead measure accuracy, the share of questions in which the true candidate scores highest. For order completion, we also measure Kendall's $\tau$ over every pair that involves an inserted balloon, which at $|P|{=}1$ is the ordering $\tau$ with four distractors among the candidates, where distractors are counted as 0 (random).

\myparagraph{Training.} Every model is trained on the training books of COMICS with AdamW (weight decay $0.01$), a linear warm-up over the first 200 steps (none for absolute position) and batches of 64 windows of 128 balloons. For each model, we choose the recipe (mixed training lengths or not), the learning rate, its schedule and the number of epochs on a common grid, and keep the run with the best mean of validation ordering $\tau$ and filling accuracy (\cref{app:training}). Every result trained on COMICS in \cref{sec:results} compares the mean of three training seeds. \ours{} is also fine-tuned on ComicsPAP and appears only in \cref{tab:comicspap} and in the comics of \cref{sec:applications}. We use one H100 GPU for all experiments.
\begin{figure*}[ht]
  \centering
  \raisebox{-0.00000pt}{\includegraphics[trim=20 20 20 20]{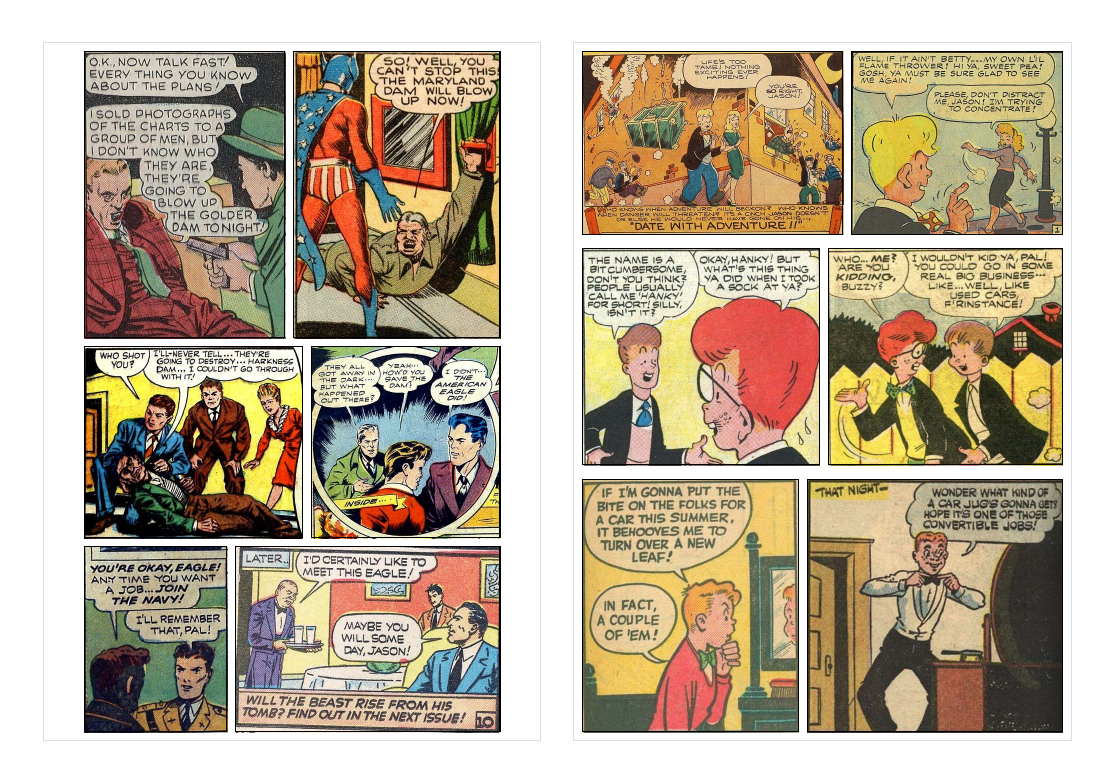}}%
  \caption{\textbf{A double page that does not exist.} Twelve panels from different public-domain books, selected and composed by \ours{}.}
  \label{fig:double_page}
\vspace{-4pt}
\end{figure*}
\begin{figure*}[t]
  \vspace*{-4pt}
  \centering
  \raisebox{-0.00000pt}{\includegraphics[trim=20 20 20 20]{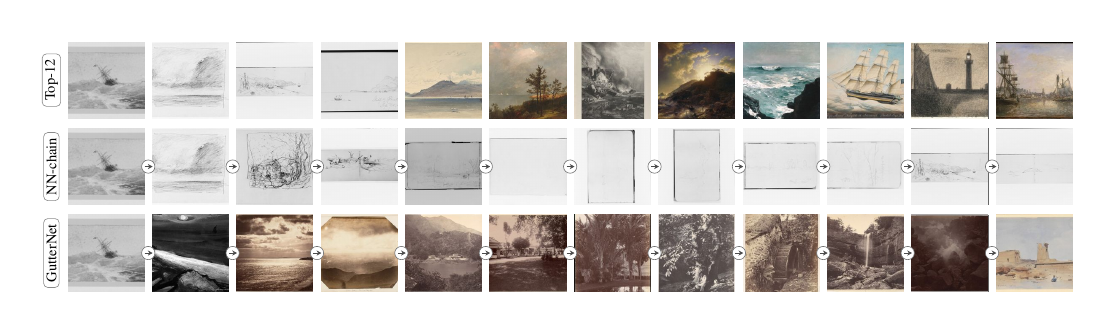}}%
  \caption{\looseness=-1 \textbf{Narrativized search (``ship'', top 1/15)}. Given a collection of 14{,}262 public-domain objects from The Met~\cite{met2017openaccess}, we show the top-12 search results for the word ``ship'' (top). To create a narrative, one can use \ours{} (bottom) to query a narrativized search result given the first image and text over the whole collection. Using a nearest-neighbor chain drifts significantly (middle). See \cref{sec:applications} for more details.}
  \label{fig:narrative_search}
\vspace{-6pt}
\end{figure*}

\subsection{Results}
\label{sec:results}

We compare the five approaches on ordering, on filling and on the partial orders in between (\cref{sec:problem}), on the tasks of balloon and panel ordering, filling and in between in COMICS, and sequence filling in ComicsPAP (\cref{sec:data}). We show that \ours{} works well in all tasks with varying $N$, is better than any other baseline and close to its sibling method of absolute position (d), while being more flexible. Pairwise methods (a, b) seem to perform better than nearest neighbors in ordering but fail in filling, while autoregressive methods (c) perform reliably in filling but don't scale well with $N$. Chaining nearest-neighbor proposals performs better than random in both tasks.

\myparagraph{Ordering.}
As seen in \cref{fig:scaling_balloons}a, on multimodal balloon ordering (\cref{sec:data}) \ours{} is first at every length or on par (absolute position (d) at $N{=}5$ and pairwise distance (b) at $N{=}512$), with its $\tau$ falling from \balTauFive{} at $N{=}5$ to \balTauOneTwenty{} at $N{=}120$, as longer windows are harder for every method. The autoregressive pointer (c) is strong on short windows and decays fast, as each wrong pick corrupts the prefix of every later step. Pairwise models (a, b) instead start lower but stay flat, so the two cross around $N{=}20$ and $40$. Absolute position (d) is almost on par with \ours{}. Unlike \ours{}, it is less flexible, as it has fixed positions and can't grow above $N{=}128$. Our method remains the best beyond the training length at $N{=}256$ ($\longGNTwoFiftySix{}$ vs. $\longPDTwoFiftySix{}$ for (b)) and drops to the same level as the pairwise models at $N{=}512$. Interestingly, at $N{=}120$, every method orders balloons far apart in the story better than nearby ones. For example, \ours{}'s $\tau$ is $\nfGNNear{}$ on pairs at most ten balloons apart and $\nfGNFar{}$ on pairs further apart. In fact, its lead over (d) comes from nearby pairs ($\nfGNNear{}$ against $\nfAPNear{}$ vs. $\nfGNFar{}$ against $\nfAPFar{}$ for elements that are far apart). It also better preserves the immediate sequence, with \nfGNSucc{} of the balloons directly following the balloon that precedes them, against \nfAPSucc{} for absolute position (d), \nfARSucc{} for the autoregressive pointer (c), which drifts in long contexts, and \nfRDSucc{} for a random order. Qualitatively in \cref{fig:generated_compare}, a woman asks a medium to call up her dead husband (1--2), his ghost accuses her of having wished him dead (3--6), the other ghosts condemn her (7--8), and he tells her she will join him in death (9--10). \ours{} keeps 1--6 in order and only swaps the last two pairs (9--10 before 7--8), whereas the pointer swaps 3--4, jumps ahead to the end (9--10) and is then forced to place 5--8 after it.

\myparagraph{Filling.} \Cref{fig:scaling_balloons}b shows filling on the same balloons and view, with $|K|{=}N$ candidates, so that the candidates grow with the window. \ours{} is first at every $N$. The autoregressive model (c) doesn't scale with the number of candidates, while the pairwise models (a, b) drop toward chance. With $|K|{\le}N$ (\cref{fig:kgrid}), \ours{} beats absolute position in all \kgCells{} settings. On ComicsPAP (\cref{tab:comicspap}), five panels per question, \ours{} matches the fine-tuned Qwen arms (\cpapJoint{} vs. $0.66$--$0.71$) with about 400 times fewer parameters when fine-tuned on ComicsPAP. When not, it is already far above Qwen zero-shot (\cpapZeroBalloon{} vs. $0.32$).

\myparagraph{Completion.} \Cref{fig:reveal_ratio} measures performance between tasks from ordering ($\rho \to 0$) to filling ($\rho \to1$) using 120-balloon test windows, with four distractors among the candidates at every $\rho$. As ordering and filling are one operation at different depths for \ours{}, it is first at every $\rho$ when the input slots are not revealed (\cref{fig:reveal_ratio}a, solid), where it works much better than (d), which requires predefined slots. When revealed (dashed), (d) is slightly ahead up to $\rho{=}0.25$ ($0.61$ vs. $0.58$ at $\rho{=}0.1$) and \ours{} is better from $\rho{=}0.5$ on ($0.84$ vs. $0.83$). With a revealed prefix, \ours{} leads up to $\rho{=}0.5$ and from $\rho{=}0.97$ on, and the autoregressive model, which continues a prefix by design, is ahead by up to $0.02$ in between. Near filling, pairwise methods completely fail, as they have no way of using the existing order.

\subsection{Ablating modality and architecture}
\label{sec:ablations}\label{sec:modalities}

\myparagraph{Training and inference}. Mixed training lengths matter most for \ours{}. Training on windows of $N_{t}=128$ balloons only, instead of mixed lengths, costs \ours{} $0.163$ to $0.233$~$\tau$ for $N_{i}\in[5,20]$, against $0.101$ to $0.143$ for pairwise order (a) and at most $0.063$ for the autoregressive pointer (c). Using relative rank (\cref{sec:arch}) lets one model serve every length: within \ours{}, tags on a fixed scale instead of relative rank cost $0.026$~$\tau$ at $N{=}120$. Bidirectionality also matters for \ours{}, where inference from the left neighbor alone has similar performance in ordering but, as expected, degrades for filling ($0.757$ against $0.877$ on windows of 5 balloons): the right-hand neighbor matters when performing inference on a single gap.

\myparagraph{Fine-tuning on ComicsPAP} alone makes \ours{} forget long sequences (\cref{tab:comicspap}; $\tau$ at $N{=}120$ drops from \forgetVfour{} to \forgetCpap{} for balloons), as its questions never show more than nine elements or more than one missing. Mixing COMICS batches into every fine-tuning step prevents this, where joint fine-tuning keeps \forgetJoint{}. Panel pretraining transfers slightly better to ComicsPAP than balloon pretraining (\cpapPanel{} vs. \cpapBalloon{} after fine-tuning), and pretraining on COMICS is worth \cpapPretrainGain{} over training on ComicsPAP from scratch.

\myparagraph{Modalities} (\cref{fig:modalities}). Every method is trained on each view of the same balloons: its \vtext{text}, its panel's \vimg{image}, or \vboth{both}. Image orders balloons better than text for \ours{}, absolute position and the autoregressive model, while the two pairwise models reach only $\tau\approx0.2$ from either one alone. Using both modalities (multi) beats both in ordering for every trained method, with \ours{} scoring \modTextOT{}, \modImageOT{} and \modFusedOT{}, respectively. This agrees with the complementarity-of-signals argument of \iyyer. We don't perform extra experiments for panel order, as balloon order mostly covers it: with the true panel order and a random order inside each panel, $\tau{=}0.990$, whereas with a random panel order and the true order inside each panel, $\tau{=}0.011$.

\subsection{Applications}

\label{sec:applications}
\myparagraph{Comic sequences that do not exist.}
In our corpus, we notice that for $92\%$ of panels and $93\%$ of balloons, some \emph{other} book holds an element closer in embedding space than the element that actually comes next (see the Appendix). This allows us to perform the following thought experiment: what if we could combine different pages of a comic into one storyline? \Cref{fig:double_page} shows the result of the following inference algorithm: starting from one panel, we fill one by one the neighbor that scores highest in \ours{} as the next panel out of the $k$ nearest neighbors of the last panel placed, each from a book not used yet, keeping the $B$ best partial sequences at every step (beam search), until we have twelve panels. In \cref{fig:double_page}, we display the result from 64 different random start panels, each with the 25 settings $(k,B) \in \{8,16,32,64,128\} \times \{1,2,4,8,16\}$, where the average probability of placing a removed panel back where it was is maximized  ($k{=}32$, $B{=}16$). The produced story holds together: on the left page, a man confesses that saboteurs will blow up a dam, and a masked hero saves it and is offered a job in the Navy, and the butler named Jason wants to meet him. Then, on the facing page, we have the story of Jason, showing him at what looks like a young age, hoping to get a nice car. For more examples, see the appendix.

\vspace{2pt}
\myparagraph{Narrativized search.} As discussed in our introduction (\cref{sec:intro}), search diverges from a narrative~\cite{manovich1999database} because it's not made to compose things in a narrative way. Instead, one can use \ours{} to provide narrativized search results. We run our inference algorithm on the catalog texts and photographs of 14{,}262 public-domain objects of The Met~\cite{met2017openaccess} on the first image result of the query ``a ship'' (highest coherence among 15 examples). Compared with the top retrievals and the nearest-neighbor chain, which drifts into the pages, \ours{} instead weaves a voyage: from a ship in a stormy sea to a coast, mountains, then palms, waterfalls, a volcano, and a temple. We don't expect this method to work reliably out of domain, yet we believe it demonstrates the potential for introducing narrative back to search.

\subsection{Limitations}
\label{sec:limitations}
Distinguishing how much of what the models learn is story and how much is local continuity remains challenging. Models may focus on consecutive panels that share color, characters and printing artifacts. In fact, nearest-neighbor chaining follows such similarity alone, reaching $\tau{=}0.57$ at $N{=}5$ but only $0.09$ at $N{=}120$, while \ours{}'s lead over it grows from $0.15$ to $0.29$. This suggests that at long range \ours{} uses more than surface similarity, but we cannot tell how much of it is story. Even if a bad narrative is easy to spot, a good narrative is not. For example, while arranging scenes at scale, it might be possible to reshuffle the order of certain scenes without hurting the story of a comic, meaning that certain failures in ranking are more important than others. This is captured neither by our metrics nor by our data. Additionally, a shuffled comic is by definition something that breaks closure, as it merges different comic worlds into one. Quantifying when this merge is meaningful remains ambiguous, especially at scale.

\vspace{-6pt}
\section{Conclusion}
\label{sec:conclusion}
This paper formalizes sequence filling and ordering as two ends of a problem we call order completion. We study it on comics as they provide a true multimodal ordering signal in the form of narrative. We introduce a method and architecture called \ours{} that beats all other approaches in roughly every setting across modalities and tasks, by learning to flexibly insert elements into the gutters of a comic sequence. Through examples such as creating a comic sequence that doesn't exist, or returning a search result in the form of a narrative, we hope that our approach will motivate further research in modeling multimodal narrative priors.

\paragraph{Acknowledgments}
The seed to work on neural ordering started a long time ago and was greatly informed by discussions with Alexei Efros during my 3rd BAIR visit in 2024. An earlier prototype in the direction of this work, only with text balloons and using pointer networks, was developed as a result of a close dialogue with Ilan Manouach, and was presented at COMMA 2026: Comics \& Machines~\cite{comma2026}. I thank both for the inspiration and the motivation. This project was partly enabled by P1-DTU-HPC Compute~\cite{DTU_DCC_resource}.

\paragraph{LLM Usage Statement}
Claude Opus 5.5 (Max) was used throughout this work as a research assistant for collecting data, related work, planning and running experiments, making figures, and writing the text. All content in this text has been read, edited, and approved by its author. Having a coding agent allowed us to perform better research by helping us create multiple bespoke websites to better understand, navigate, and improve our results throughout this process, as well as by helping us fetch all the necessary quantitative information related to different outputs of our method, which would be infeasible to organize and collect otherwise.

{\small \setlength{\bibsep}{2pt} \linespread{0.94}\selectfont \clubpenalty=10000 \widowpenalty=10000

}

\clearpage
\flushbottom
\setcounter{topnumber}{2}
\setlength{\textfloatsep}{10pt}\setlength{\dbltextfloatsep}{10pt}\setlength{\intextsep}{10pt}\setlength{\floatsep}{10pt}\setlength{\dblfloatsep}{10pt}
\maketitlesupplementary
This supplementary material gives additional details on our methods, data and experiments. First, we further detail our experiments (\cref{Approach}). Second, we detail the datasets, how we rebuild COMICS, how we fine-tune \ours{} and Qwen2.5-VL on ComicsPAP, and how we build and evaluate our benchmarks (\cref{app:corpus}). Third, we further analyze the main results and extend our filling and order-completion experiments (\cref{app:results}). Fourth, we give further ablations (\cref{app:ablations}). Finally, we specify the algorithm for generating comic sequences that do not exist and narrativized search, and show more examples of generated comics (\cref{app:comics}).

\appendix

\setcounter{figure}{0}\setcounter{table}{0}\setcounter{algorithm}{0}
\renewcommand{\thefigure}{S\arabic{figure}}\renewcommand{\thetable}{S\arabic{table}}\renewcommand{\thealgorithm}{S\arabic{algorithm}}
\section{Training Details}\label{app:training}
\label{Approach}
We train every model with the same optimizer settings, and use the validation set to choose the training lengths and the number of epochs of each method. All our choices and training details are provided below.

\begin{table}[t]\centering\small
\caption{\textbf{Best configuration per method.} Validated at seed 0.}\label{tab:selected}
\resizebox{\columnwidth}{!}{%
\begin{tabular}{@{}lccccc@{}}\toprule
Method & Recipe & Schedule & Learning rate & Epochs & Score \\ \midrule
\ours{} & mixed lengths & cosine & $10^{-3}$ & 1{,}200 & $0.719$ \\
(a) pairwise order & nested & cosine & $2.5{\times}10^{-4}$ & 1{,}200 & $0.387$ \\
(b) pairwise distance & nested & constant & $10^{-4}$ & 1{,}200 & $0.371$ \\
(c) autoregressive & mixed lengths & cosine & $10^{-4}$ & 1{,}200 & $0.580$ \\
(d) absolute position & nested & cosine & $5{\times}10^{-4}$ & 2{,}400 & $0.685$ \\ \bottomrule
\end{tabular}}
\end{table}

\myparagraph{Checkpoints.} During training, we evaluate the model every 20 epochs on a fixed 5\% of the validation windows, and keep the checkpoint with the best ordering $\tau$, as early stopping.

\myparagraph{Selection.} All methods are trained with AdamW (weight decay $0.01$, gradient clipping at $1$) on batches of 64 windows, with a 200-step linear warm-up followed by a constant or a cosine schedule. Training windows are built in one of three ways. 
Either every window holds 128 balloons, or each batch is cropped to runs of 8 to 128 balloons, with half of them at 128 (\emph{mixed lengths}), or the loss of each window is added to the mean loss of runs of 8 to 64 balloons cut from it (\emph{nested}). 
For each method, we select the recipe, schedule, learning rate and number of epochs that maximize the mean of validation ordering $\tau$ and filling accuracy on windows of 5 to 120 balloons. We search from coarse to fine with one seed per run. First, the recipe and schedule, at a learning rate of $5{\times}10^{-4}$ for 1{,}200 epochs, then we search for the learning rate, from $10^{-4}$ to $10^{-3}$, and finally we investigate longer training, from which only absolute position profits. \Cref{tab:selected} lists the selected configurations, each trained with two more seeds. Absolute position keeps an earlier run without warm-up that scores the same, and \ours{} and pairwise order were retrained at their selected configuration once the duplicate-text rule (Scoring, below) was added to their training losses.

\myparagraph{Dataset format.} Every method sees the same training windows. What changes is the dataset format, in terms of the input and output given. \ours{} places a random subset of 1 to $N{-}1$ elements of the window, not a prefix, and predicts the gutter of every other element. Without the warm-up, its pre-norm encoder collapses to giving every gutter the same score. Absolute position reveals each element with a probability $\rho\sim\mathcal{U}(0,1)$ drawn per window, and predicts the slot of every hidden element. The autoregressive model is given the true prefix at every step (teacher forcing) and predicts the next element. Pairwise order and pairwise distance see every pair of the window.

\myparagraph{Fourier features.} Each placed element is tagged with its relative rank: the element at rank $r$ among the $|P|$ placed receives the Fourier features of $u=r/(|P|{-}1)$, that is, $[u,\sin(\pi2^{j}u),\cos(\pi2^{j}u)]_{j<10}$.

\begin{table}[t]\centering\small
\caption{\textbf{Autoregressive model ablation (c)}. Validated at seed 0.}\label{tab:ar}
\resizebox{\columnwidth}{!}{%
\begin{tabular}{@{}llccc@{}}\toprule
Architecture & Positions & Ordering & Filling & Score \\ \midrule
decoder-only & sinusoidal & $0.310$ & $0.806$ & $0.558$ \\
decoder-only & learned & $0.306$ & $0.756$ & $0.531$ \\
encoder-decoder & none in the encoder & $0.364$ & $0.795$ & $\mathbf{0.580}$ \\
encoder-decoder & sinusoidal in the encoder & $0.317$ & $0.770$ & $0.543$ \\
encoder-decoder & learned in the encoder & $0.373$ & $0.770$ & $0.571$ \\ \bottomrule
\end{tabular}}
\end{table}

\myparagraph{Autoregressive model (c).} Given the elements placed so far, the autoregressive architecture scores every remaining element as the next one, placing one at a time. Two architectures are common for it. As it is based on a transformer decoder, we ablate whether a decoder-only or an encoder-decoder architecture works better, and whether learned or sinusoidal positional embeddings work better. We compare these five variants on validation, with the recipe, schedule and learning rate of the best autoregressive run of the grid (mixed lengths, cosine, $10^{-4}$). \Cref{tab:ar} gives their validation scores. The encoder-decoder without positions in the encoder scores best, and it is model (c) in the paper. Learned positions in the encoder order slightly better ($0.373$ against $0.364$) but fill worse ($0.770$ against $0.795$), and sinusoidal ones do worse at both.

\myparagraph{Scoring.} Some windows contain balloons with exactly the same text, such as two balloons that both say ``No!''. About 3.5\% of the test text pairs are such pairs. Their text features are identical, so their text gives no hint of which one comes first. In training, we therefore accept either order for them. \ours{}, absolute position and the autoregressive model are allowed to place either of the two first, and the two pairwise models leave such pairs out. Still, this rule hardly changes the results, where \ours{} scores $0.721$ on validation instead of $0.719$, and pairwise order $0.392$ instead of $0.387$. We use the plain Kendall $\tau$ for evaluation.

\begin{table}[t]
  \centering\small
  \setlength{\tabcolsep}{4.5pt}
  \caption{\textbf{Statistics} of our rebuild of COMICS~\cite{iyyer2017gutter}. }
  \label{tab:stats}
  \begin{tabular}{lr}
    \toprule
    Books (train / val / test) & 3{,}928 (80/10/10 by book) \\
    Balloons (detected) & 1{,}768{,}862 \\
    \quad ordered by the models & 1{,}739{,}010 \\
    Panels (detected) & 1{,}167{,}586 \\
    \quad in the split books & 1{,}164{,}554 \\
    Balloons per panel (mean) & 1.51 (test windows: 1.75) \\
    Balloon test windows (per $N$) & 2{,}120 \\
    ComicsPAP train / val & 23{,}604 / 262 \\
    \bottomrule
  \end{tabular}
  
\end{table}
\begin{figure*}[t]
  \centering
  \raisebox{-12.49998pt}{\includegraphics[trim=20 20 20 20]{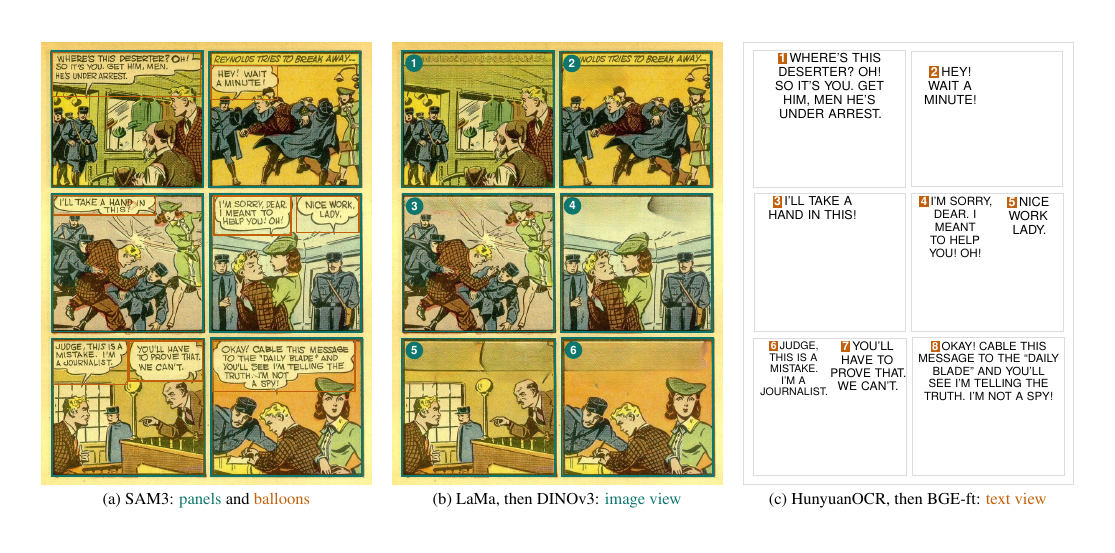}}%
  \caption{\textbf{Rebuilding COMICS.} Our pipeline on a public-domain COMICS page. (a)~SAM3 detects \vimg{panels} and \vtext{balloons}. (b)~Balloons are erased with LaMa before the panels are cut and embedded (\vimg{image view}); the numbers give the induced panel order. (c)~Balloons are transcribed and embedded (\vtext{text view}), and numbered in the target order, panel by panel and from top to bottom inside a panel. The \vboth{multi} feature joins the text of a balloon and its panel.}
  \label{fig:pipeline}
\end{figure*}

\section{Datasets}
\label{app:corpus}
\subsection{COMICS}

COMICS~\cite{iyyer2017gutter} ships page scans, automatically extracted panels (1{,}229{,}664) and text boxes (2{,}368{,}502, located inside panel crops), as well as human annotations for 443 pages. We keep the books, the scans, the human annotations, which we use for validation, and the transcriptions, which we use to fine-tune BGE (see below). We rebuild the balloons and the panels starting from the scans, since erasing a balloon requires its precise shape. \Cref{fig:pipeline} illustrates our pipeline and \cref{tab:stats} gives the statistics of the resulting corpus.

\myparagraph{Panels and balloons.} SAM3 recovers $82.1\%$ of annotated panels at an IoU of at least $0.5$. We assign each balloon to the panel that holds at least half of it, which holds for $98.9\%$ of the balloons, and otherwise to the nearest panel. Balloons are erased with a page-level mask before the panels are cut.

\myparagraph{Reading order.} The panel order induced by our detections reaches $\tau{=}0.990$ on 408 annotated pages. Inside a panel, we sort balloons from top to bottom. This matches a row-wise reading at only $\tau{=}0.52$, but moves the metric by about $1\%$ (\cref{sec:modalities}). Narration captions are not detected, so their text stays in the image view. According to the annotation of COMICS, they are a quarter of its text boxes (600{,}062 of 2{,}368{,}502). Their text is missing from the text view, while the image view still shows them. They never become ordering targets, since sequences are made only of balloons.

\myparagraph{Fine-tuning BGE.} BGE-ft is BGE fine-tuned contrastively on 627{,}338 pairs of text boxes that are at most three boxes apart in the training books. We keep the OCR failures, $2.98\%$ of the transcriptions, as they are.

\myparagraph{Windows.} For training, each item is a run of 128 consecutive balloons from a book of at least 256 balloons; books are drawn according to their length, and the first balloon of the run is always given. For testing, we use 2{,}120 windows of 128 consecutive balloons from the test books (and 2{,}160 from the validation books). For a window length $N$ below 128, we take $N$ consecutive balloons from each window, starting at a position drawn once with a fixed seed, so that every method sees the same balloons; for $N{=}256$ and $512$, we take 491 and 119 windows from whole books. For filling, we keep the \kgWindows{} windows whose book has at least 119 balloons outside the window with a text different from the answer's. The distractors are drawn from these balloons, and the candidates are nested: the set of 10 candidates contains the set of 5, and so on.

\subsection{ComicsPAP}
\label{app:comicspap}
\myparagraph{Data.} ComicsPAP~\cite{vivoli2025comicspap} has a training split (23{,}604 sequence-filling questions), a validation split (262) and a held-out test split, which is scored through the benchmark's evaluation server. We fine-tune on the training questions and report accuracy on the 262 validation questions. ComicsPAP ships no text, so we transcribe its panels with the same pipeline as COMICS, one panel at a time.

\myparagraph{\ours{}.} For a ComicsPAP question, \ours{} places the four context panels, tagged with their slot $s/4$ in the strip, and scores the five candidates at the gap. When fine-tuning, we use cross-entropy over the five candidates. We start from the balloon checkpoint and train for 60 epochs with AdamW, a learning rate chosen among $5{\times}10^{-6}$, $10^{-5}$ and $2{\times}10^{-5}$ on the held-out training questions below. $2{\times}10^{-5}$ is selected for joint fine-tuning, $10^{-5}$ is selected for the image-only model and $5{\times}10^{-6}$ otherwise, including 200 warm-up steps, a weight decay of 0.01 and batches of 128 questions.
Joint fine-tuning adds, at every step, one batch of 64 COMICS balloon windows and one of 64 panel windows. We choose the checkpoint, epoch 0 included, on 8\% of the ComicsPAP training questions, which share no panel with the rest. When training from scratch, we use a learning rate of $3{\times}10^{-4}$. Pretraining on panels runs for 800 epochs on the multi view and 500 on the image view, on runs of 5 to 128 panels.

\myparagraph{Qwen2.5-VL-7B.} We prompt Qwen and score its answers in the format of ComicsPAP. The authors of ComicsPAP released a LoRA adapter~\cite{hu2022lora} for Qwen2.5-VL-7B, trained on the five tasks of their benchmark (rank 8, $\alpha{=}16$, a constant learning rate of $2{\times}10^{-4}$, 5{,}000 steps of 128 examples, on H100 GPUs~\cite{vivoli2025comicspap}). It reaches $0.691$ on the 262 validation questions. We train four more adapters with their training script and the same settings, but on sequence filling only and for 600 steps of 128 examples, each for 10 to 14 hours on one H100 GPU. Two of them also see 16{,}000 sequence-filling questions built from COMICS. These adapters test whether Qwen closes the gap to \ours{} when it is trained on the same data: on sequence filling, as \ours{} is fine-tuned, and on COMICS, on which \ours{} is pretrained. If COMICS were what makes the difference, the COMICS questions should help Qwen as well. With seeds 42 and 1, the adapters reach $0.656$ and $0.683$ without the COMICS questions, and $0.714$ and $0.672$ with them, so the COMICS questions do not help consistently.

\section{Results}
\label{app:results}

\subsection{Near and far pairs}
\label{app:baselines}
\begin{figure}[t]
  \raisebox{-0.00000pt}{\includegraphics[trim=20 20 20 20]{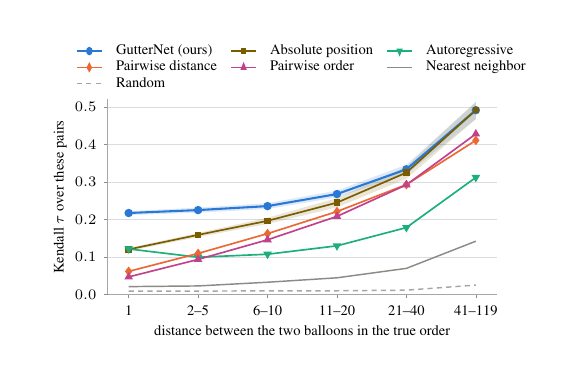}}%
  \caption{\textbf{Near and far pairs.} Kendall $\tau$ at $N{=}120$ over the pairs of balloons that lie at a given distance in the true order (2{,}120 test windows). Every trained method orders distant balloons better than neighbors. \ours{} leads on nearby pairs, and absolute position catches up on distant ones. Trained models are the mean of three seeds, with bands being 95\% intervals.}
  \label{fig:nearfar}
\end{figure}

\looseness=-1 Kendall $\tau$ counts every pair of balloons alike, whether they are neighbors or far apart in the true order. \Cref{fig:nearfar} splits it at $N{=}120$ by the distance between the two balloons of a pair. Every trained method orders distant pairs better than nearby ones: the coarse order of a window, what comes early and what comes late, is easier than the order of neighboring balloons. The lead of \ours{} comes from nearby pairs: on pairs at most ten apart, its $\tau$ is $0.23$ against $0.17$ for absolute position, while on pairs further apart the two are within $0.01$. \ours{} also places $28\%$ of the balloons right after their true predecessor, against \nfARSucc{} for the autoregressive model and $17\%$ for absolute position.

\subsection{Filling with more candidates}
\label{app:kgrid}
\begin{figure*}[t]
  \raisebox{-0.00000pt}{\includegraphics[trim=20 20 20 20]{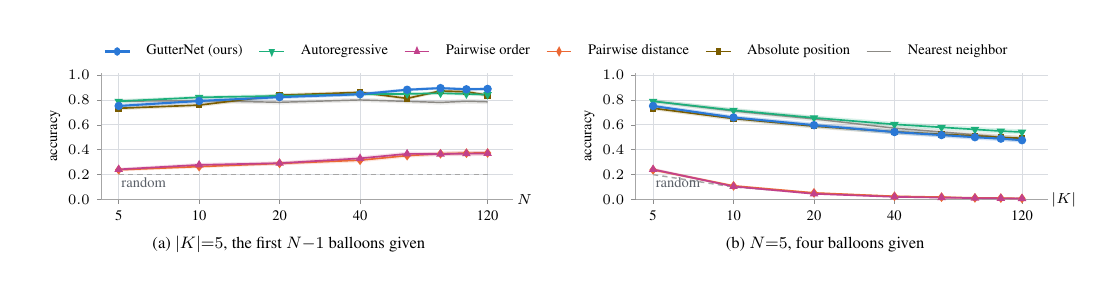}}%
  \caption{\textbf{Cloze~\cite{iyyer2017gutter}.} The first $N{-}1$ balloons of a window are given, and the next one is picked among distractors from the same book. Mean of three seeds.}
  \label{fig:cloze_last}
\end{figure*}
\begin{figure*}[t]
  \raisebox{-0.00000pt}{\includegraphics[trim=20 20 20 20]{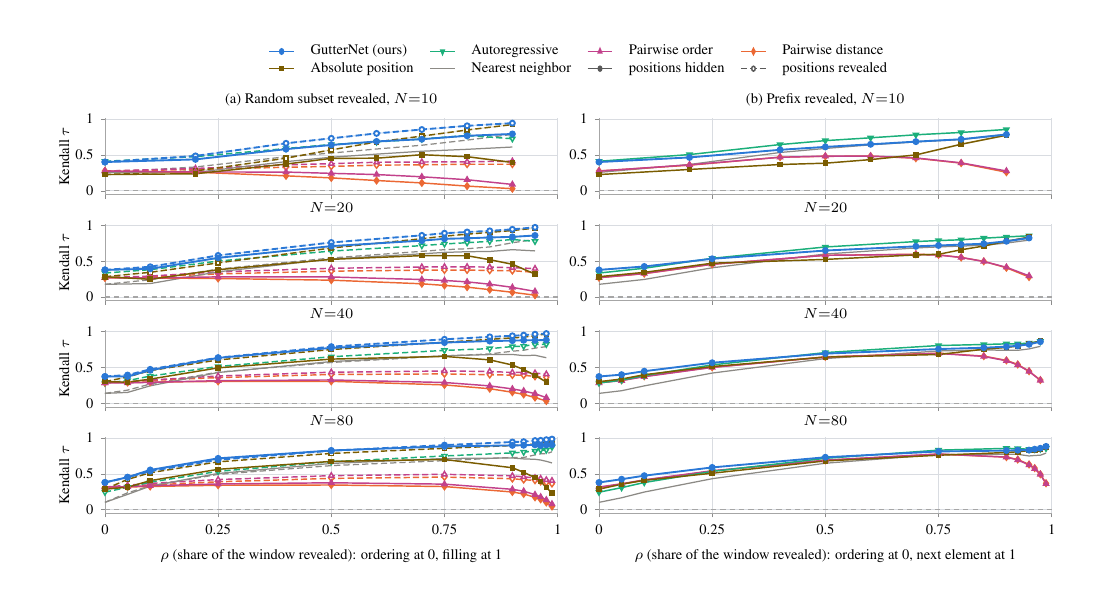}}%
  \caption{\textbf{From ordering to filling at other window lengths.} The experiment of \cref{fig:reveal_ratio}, which uses windows of $N{=}120$ balloons and four distractors among the candidates, repeated at $N{=}10$ to $80$: (a)~a random subset is revealed, with its positions hidden (solid) or revealed (dashed); (b)~a prefix is revealed.}
  \label{fig:reveal_ratio_n}
\end{figure*}

\Cref{fig:kgrid} compares \ours{} with absolute position, the strongest baseline, for every number of candidates $|K|\le N$. Overall, \ours{} is better than absolute position, being ahead in every setting. In that figure, the distractors come from the same book, outside the window. With five candidates, \ours{} reaches \kgFiveLo{} at $N{=}5$ and \kgFiveHi{} at $N{=}120$, as a longer window gives more context around the gap. More candidates make the task harder: at $N{=}120$, its accuracy falls to $0.911$ when all 120 balloons are candidates. Its lead over absolute position is smallest with few candidates ($0.009$ at $N{=}40$ with five) and largest with all of them ($0.060$ at $N{=}120$).

\myparagraph{End gap.} The autoregressive model is weak at filling short windows (\cref{fig:scaling_balloons}b), partly because of how it has to score a candidate: it builds the completed sequence from left to right and multiplies the probabilities of its picks. When the missing balloon is the last one, the candidate is picked at the very last step, when it is the only element left, so it gets probability one, whichever candidate it is. The model then cannot tell the candidates apart. For these questions, one in $N$, we therefore score each candidate by the probability of picking it next after the given balloons, as in the cloze below, which asks exactly such last-position questions.

\myparagraph{Cloze.} \Cref{fig:cloze_last} evaluates the cloze task of COMICS~\cite{iyyer2017gutter}. The $N{-}1$ balloons before the gap are given in their true order, and the gap is the last position. The autoregressive model scores each candidate by its next-step probability, which is exactly what it is trained to predict. It is strong on short windows. With five candidates (\cref{fig:cloze_last}a), it stays close to \ours{}: ahead up to $N{=}20$ (by $0.038$ at $N{=}5$), level at $N{=}40$ and behind from $N{=}60$ on, by at most $0.046$ (at $N{=}120$). On windows of five balloons (\cref{fig:cloze_last}b), it is ahead of \ours{} for every number of candidates, by $0.038$ to $0.066$, while \ours{} and absolute position stay on par. However, this task is not hard, as the nearest-neighbor baseline, which picks the candidate most similar to the balloon before the gap, matches the autoregressive model up to $|K|{=}20$ and stays ahead of \ours{} at every $|K|$, so on short windows local similarity alone goes a long way. Additionally, this setting favors the autoregressive model, but it is misleading, as, given the true prefix, the model never has to recover from its own mistakes. When it orders a whole window itself, its errors accumulate and it falls far behind ($\tau{=}0.22$ at $N{=}120$, against $0.38$ for \ours{}; \cref{fig:scaling_balloons}). The cloze therefore does not contradict our main claim, that an autoregressive model cannot fill a gap anywhere in a sequence and degrades as sequences get longer: predicting the element that follows a given prefix is the one case it is built for, and even there its lead disappears on long windows. Finally, what this highlights is that cloze is not a task related to narrative modeling, but more to in-context inference.

\subsection{Order completion}
\label{app:reveal}
\Cref{fig:reveal_ratio} moves from ordering to filling on windows of 120 balloons. We detail its protocol below, and repeat it at four other window lengths in \cref{fig:reveal_ratio_n}.

\myparagraph{Protocol.} We reveal $|P|=\mathrm{clip}(\mathrm{round}(\rho N),1,N{-}1)$ balloons, for a reveal ratio $\rho$, the first one and $|P|{-}1$ others, either at random or as a prefix, with the same draws for every method. Four distractors join the hidden balloons as candidates. Each method keeps as many candidates as there are hidden balloons, the ones it scores best, and places them. \ours{} scores candidates with its gutters, pairwise order with its log-likelihood, pairwise distance with the agreement of its offsets, absolute position with its free slots, and nearest neighbor with cosine similarity. Pairwise order and nearest neighbor then insert each kept candidate in its best gap, and pairwise distance places them by least squares, with the revealed balloons fixed. When the slots are revealed (dashed curves), each gap receives its true number of balloons. After a prefix, the autoregressive model simply continues the sequence among all candidates. A placed distractor contributes 0 to each of its pairs, so that with a single hidden balloon, $\tau$ equals the filling accuracy.

\myparagraph{Other window lengths.} At $N{=}10$ to $80$ (\cref{fig:reveal_ratio_n}), \ours{} is first at every $\rho$ when the slots are hidden. When they are revealed, it leads absolute position at every $\rho$, a gap that closes as $N$ increases and is largest at $N{=}10$.
\begin{figure}[!t]%
  \centering
  \raisebox{-0.00000pt}{\includegraphics[trim=20 20 20 20]{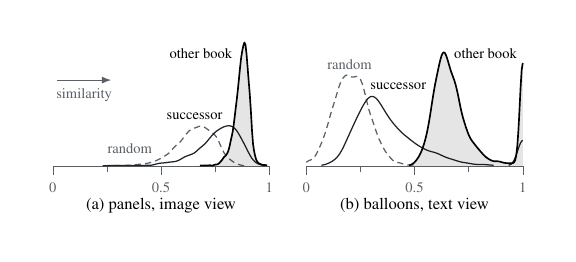}}%
  \caption{\textbf{Another book is closer than the next panel.} Cosine similarity of 4{,}000 elements from 300 held-out books to a random element, to their successor, and to the nearest element of another book. For $92\%$ of panels and $93\%$ of balloons the other book is at least as close as the successor; the peak at 1 in (b) is identical text.}
  \label{fig:redundancy}
\end{figure}
\myparagraph{Reprinted stories.} Golden Age publishers often reprinted stories, and COMICS splits its books into training, validation and test without removing such reprints~\cite{iyyer2017gutter}. A test window can therefore repeat a story seen in training, which a model could order from memory. To check that our results do not depend on this, we set aside the test windows that share at least a tenth of their balloons with a training book, not counting short ones such as ``Yes!'' (348 of the 2{,}120 windows), and score every method again on the rest. The conclusions do not change: \ours{} still leads every other method from $N{=}10$ to $120$ and trails absolute position only at $N{=}5$, as on the full test set, and it stays ahead of absolute position in every filling setting. On the reprinted windows themselves, the pairwise models gain the most, which shows that they suffer from memorization.

\subsection{Ablations}
\label{app:ablations}\label{app:components}\label{app:modalities}

Besides the ablations of \cref{sec:ablations}, three choices in the decoding of \ours{} matter. Ranking the insertions of a pass by their probability rather than their raw score is worth $0.053$~$\tau$ at $N{=}120$, as probabilities are comparable across elements, while raw scores are not. Filling every gutter with its best element at each pass, which inserts more elements per pass and so needs fewer passes, costs $0.009$ ($0.022$ at $N{=}20$), while inserting a single element per pass can gain $0.012$ but needs $N$ passes instead of $O(\log N)$. In short, the fewer elements are inserted between two re-encodings, the better the order, at the cost of runtime.

\myparagraph{Ranking rule per window length.} Three methods can rank their candidates in two ways: \ours{} the insertions of a pass by probability or by raw score, absolute position its slots by probability or by logit, and pairwise order by its greedy decoding or by a topological sort of its pairwise wins. For each method and window length $N$, we keep the rule with the higher validation $\tau$ (mean of the three seeds) and use it on test. This changes only $N{=}5$: absolute position ranks by logit there (validation $0.713$ against $0.593$; test $0.727$ against $0.607$), which puts it $0.003$ above \ours{}, and pairwise order uses the topological sort ($0.539$ against $0.535$ on test). \ours{} keeps the probability at every $N$; the raw score would give it $0.728$ at $N{=}5$ on test, but less at every other $N$. The text and image views of \cref{fig:modalities} follow the same rule.
\begin{algorithm}[!t]
  \caption{\textbf{Generating element sequences} (\cref{sec:applications}). $X$: the pool; $E$: an optional pool of ending elements; $L$: the length; $\mathrm{NN}_k(S)$: the $k$ elements of $X$ nearest to the last element of $S$, excluded ones left out; $g_{\mathrm{end}}$: the gutter after it; $g^{*}_x$: the true gutter of $x$; $f_\theta(g\mid x)$: the probability that \ours{} (\cref{sec:twofamilies}) puts $x$ in gutter $g$ of the other elements, and $f_\theta(x\mid g)$ the same scores normalized over the $k$ candidates; $\operatorname{mean}_{10\%}$: the mean value without the 10\% highest and the 10\% lowest values, for robustness to outliers; $\mathcal{S},\Theta$: starts and settings $(k,B)$.}
  \label{alg:chain}
  \small
  \begin{algorithmic}[1]
    \Function{Chain}{$s,k,B$}
      \State $\mathcal{B}\gets\{\langle s\rangle\}$, \ $v(\langle s\rangle)\gets0$
      \For{$t=2,\dots,L$}
        \State \textbf{if} $t=L$ and $E\neq\emptyset$ \textbf{then} $X\gets E$ \label{alg:end}
        \State $\mathcal{C}\gets\{S\oplus c : S\in\mathcal{B},\ c\in\mathrm{NN}_k(S)\}$\Comment{$\oplus$: append} \label{alg:cands}
        \State $v(S\oplus c)\gets v(S)+\log f_\theta(c\mid g_{\mathrm{end}})+\log f_\theta(g_{\mathrm{end}}\mid c)$\label{alg:score}
        \State $\mathcal{B}\gets$ the $B$ best sequences of $\mathcal{C}$ under $v$ \label{alg:beam}
      \EndFor
      \State \Return $\arg\max_{S\in\mathcal{B}} v(S)$ \label{alg:best}
    \EndFunction
    \Function{Coherence}{$S$}
      \State \Return $\operatorname{mean}_{10\%}\,\{\log f_\theta(g^{*}_x\mid x) : x\in S\}$ \label{alg:coh}
    \EndFunction
    \Function{Comic}{$\mathcal{S},\Theta$}
      \For{$s\in\mathcal{S}$ and $(k,B)\in\Theta$}
        \State $S\gets\Call{Chain}{s,k,B}$
      \EndFor
      \State \Return the most coherent $S$ \label{alg:runs}
    \EndFunction
  \end{algorithmic}
\end{algorithm}

\section{Applications}
\label{app:comics}\label{app:redundancy}

\myparagraph{Offensive content.} COMICS contains period slurs and racist caricatures, so we screen panels from the pool before composing pages. First, we remove every panel whose dialogue contains one of 22 slurs, a caricature word such as ``savages'', or a word that marks a setting these comics draw with caricature, such as ``jungle'' or ``Apache''. Second, we use Visual Jev~\cite{yu2026visualjev} to remove the panels it flags as racist caricature, mock accent or slur, setting its threshold so that it catches all 35 such panels we had found ourselves. Finally, we remove panels that our coding agent flagged, which leaves 499{,}779 panels and 229 endings.

\myparagraph{Cross-book neighbors.} In \cref{fig:redundancy}, we see a comparison, for held-out panels and balloons, of the successor of an element with its nearest element in another book. A panel's nearest panel in another book has a mean cosine similarity of $0.873$, with $0.760$ for its successor and $0.656$ for a random panel. For balloons, the nearest balloon in another book reaches $0.69$ against $0.39$ for the successor and $0.21$ for a random balloon, while $9\%$ of the balloons are repeated verbatim in some other book.

\begingroup\renewcommand{\myparagraph}[1]{\par\vspace{3pt}\noindent\textbf{#1}}
\myparagraph{Sequence generation.}\looseness=-1{} \cref{alg:chain} details the algorithm used to  generate the comic sequence of \cref{fig:double_page}. \textsc{Chain} adds one element at a time: it retrieves the $k$ elements of a pool that are most similar to the last element placed (line~\ref{alg:cands}), scores each of them as the next element of the sequence (line~\ref{alg:score}), and keeps the $B$ best partial sequences (line~\ref{alg:beam}). Instead of the left-to-right decoding of \textsc{Chain}, we can also decode top-down. After selecting a comic's ending, we give each gutter, at each pass, the element that \ours{} scores highest, out of the $k$ nearest neighbors of each of its two elements, inserting the most confident first, up to four passes for a double page. \textsc{Comic} runs \textsc{Chain} from many starts and settings and keeps the most coherent result (line~\ref{alg:runs}). \textsc{Coherence} is explained below, and the settings of each application follow it. Note that this algorithm is not used in the teaser (\cref{fig:teaser}), which instead uses a random start panel and its five nearest neighbors in DINOv3 space, from five other books. A nearest-neighbor chain can be defined as \textsc{Chain} for $k{=}B{=}1$.

\vspace{-4pt}
\myparagraph{Coherence.} To compare finished sequences, we measure how natural their order is to \ours{} (Coherence, line~\ref{alg:coh}): we take each element out in turn, ask \ours{} where it belongs among the others, and average the log-probability it gives to the element's true gutter, keeping only the values between the 10th and the 90th percentile (a 10\% trimmed mean). A log-probability is at most 0, so coherence is negative, and closer to 0 is better. Real 12-panel sequences of COMICS score $-1.09$ on average (\cref{fig:coherence_dist}): a left-out panel typically gets a probability of about one third ($e^{-1.09}$) at its true gap, against one in eleven ($-2.40$) for a uniform guess among the gaps. Shuffled, the same panels score $-3.94$. Our generated pages score much closer to 0, between $-0.01$ and $-0.07$, because generation optimizes this score, where even an average run of the double page scores $-0.23$. Decoding top-down, runs score $-0.57$ and $-1.16$ on average for 12 and 49 panels, closer to real comics (\cref{fig:coherence_dist}). Note that high coherence means that \ours{} finds the order natural, not that the story is better than a real one. Even for standard language models, prior work has discussed~\cite{holtzman2020curious} that they produce text that is more probable than what people write.

\begin{figure}[t]
  \raisebox{-0.00000pt}{\includegraphics[trim=20 20 20 20]{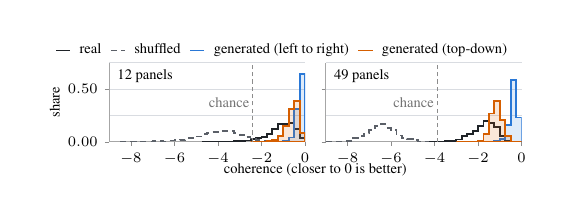}}%
  \vspace{-3pt}
  \caption{\textbf{Coherence of real, shuffled and generated sequences.} We show the distribution of sequence coherence over COMICS sequences (both real and shuffled) and every run of our generation.}
  \label{fig:coherence_dist}
\vspace{-3pt}
\end{figure}

\vspace{4pt}
\myparagraph{Narrativized search.} To provide results for our algorithm to pick, we run 15 queries, each with the same 25 settings of $k$ and $B$ (375~runs), and keep the most coherent run for each query, selecting the elements that maximize coherence. From most to least coherent, we have the following queries: ``a ship'', ``a garden'', ``a hunt'', ``death'', ``a journey'', ``music'', ``war'', ``the sea'', ``a horse'', ``tea'', ``a mother and child'', ``a feast'', ``dance'', ``a wedding'', and ``clothes''. The most coherent (``a ship'', $-0.014$) is shown in \cref{fig:narrative_search} and the second to fifth (``a garden'' $-0.020$, ``a hunt'' $-0.030$, ``death'' $-0.036$ and ``a journey'' $-0.037$) in \cref{fig:narrative_search_garden}. For comparison, the 64 double pages from which \cref{fig:double_page} is taken start with $-0.011$, $-0.011$, $-0.014$, $-0.019$ and $-0.022$, and cross $-0.03$ at the 10th and $-0.04$ at the 21st, which makes the last two pictured results less probable. Note that, to make search tractable, we use nearest neighbors, which could lead to suboptimal results.

\vspace{4.4pt}
\myparagraph{Long comic.}\label{app:longcomic}\looseness=-1{} In \cref{fig:comic_long,fig:comic_long_354,fig:comic_long_3093,fig:comic_long_426,fig:comic_long_381} and in \cref{fig:comic_long_fill_3061,fig:comic_long_fill_223,fig:comic_long_fill_3795,fig:comic_long_fill_3461,fig:comic_long_fill_2384}, we show a variant where we select the best left-to-right and top-down sequences, respectively, between the fixed start of a real cover and a fixed end of real end panels (line~\ref{alg:end}). An ending is the last panel of the final story page of another book, ad pages skipped, and only if it reads ``The End'', verified by Qwen3-VL-8B~\cite{qwen3vl}. From 944 covers, we run it with the 25 settings of $k$ and $B$ (23{,}600~runs), keep the most coherent run of each cover, and show the five most coherent of these 944 comics. COMICS contains reprints, so we drop two copies of the same drawing, or else keep only one of them. 

\par\endgroup
\clearpage
\begin{figure*}[p]
  \centering
  \raisebox{-0.00000pt}{\includegraphics[trim=20 20 20 20]{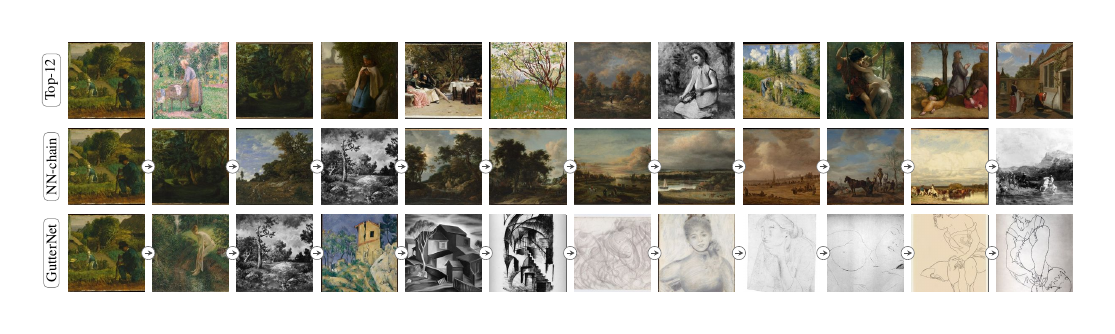}}%
  \par\vspace{10pt}
  \raisebox{-0.00000pt}{\includegraphics[trim=20 20 20 20]{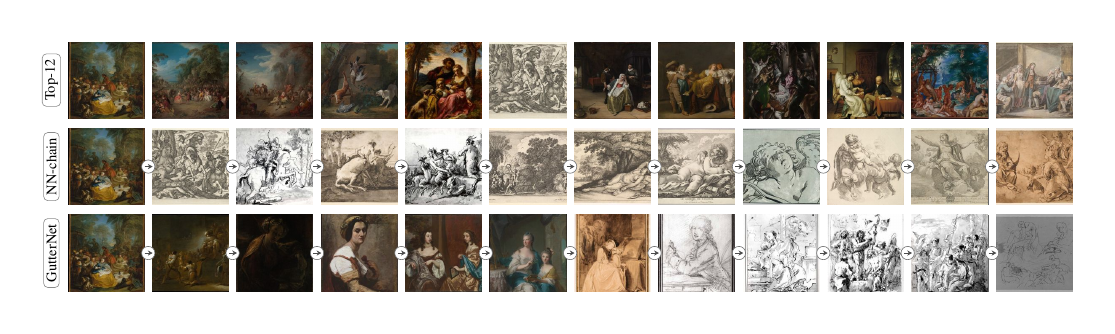}}%
  \par\vspace{10pt}
  \raisebox{-0.00000pt}{\includegraphics[trim=20 20 20 20]{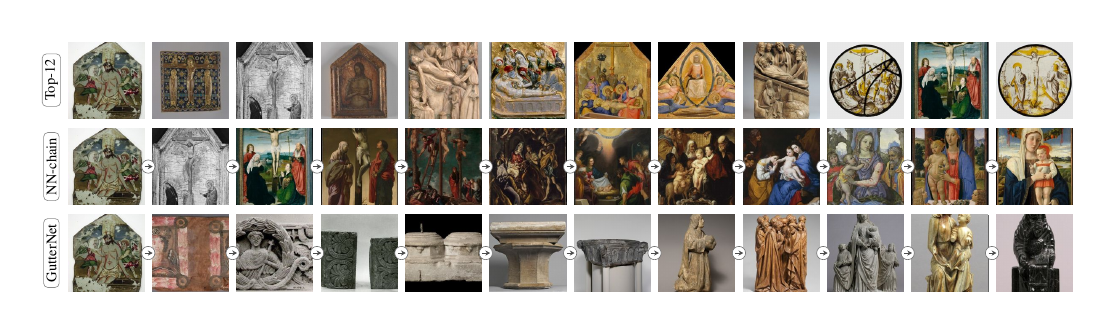}}%
  \par\vspace{10pt}
  \raisebox{-0.00000pt}{\includegraphics[trim=20 20 20 20]{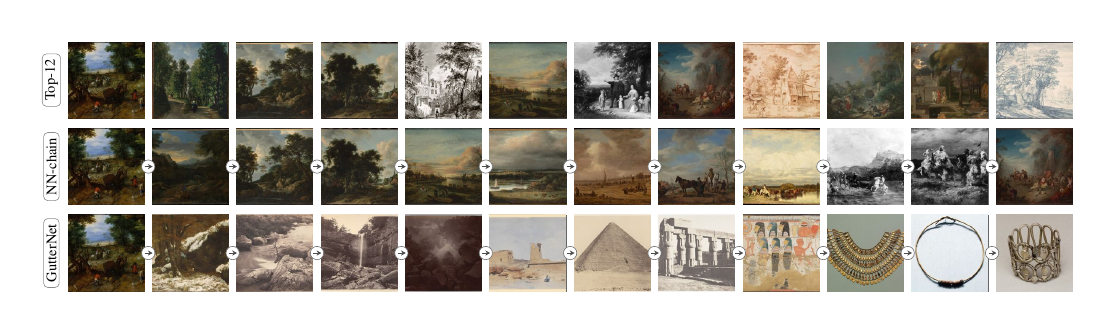}}%
  \caption{\textbf{Narrativized search (2--5 most coherent).} From the top, ``a garden'', ``a hunt'', ``death'' and ``a journey'', sharing the same rows as \cref{fig:narrative_search}: the top-12 similar elements (top), a nearest-neighbor chain (middle) and \ours{} (bottom). See \cref{app:comics}.}
  \label{fig:narrative_search_garden}
\end{figure*}
\begin{figure*}[p]
  \centering
  \raisebox{-308.46936pt}{\includegraphics[trim=20 20 20 20]{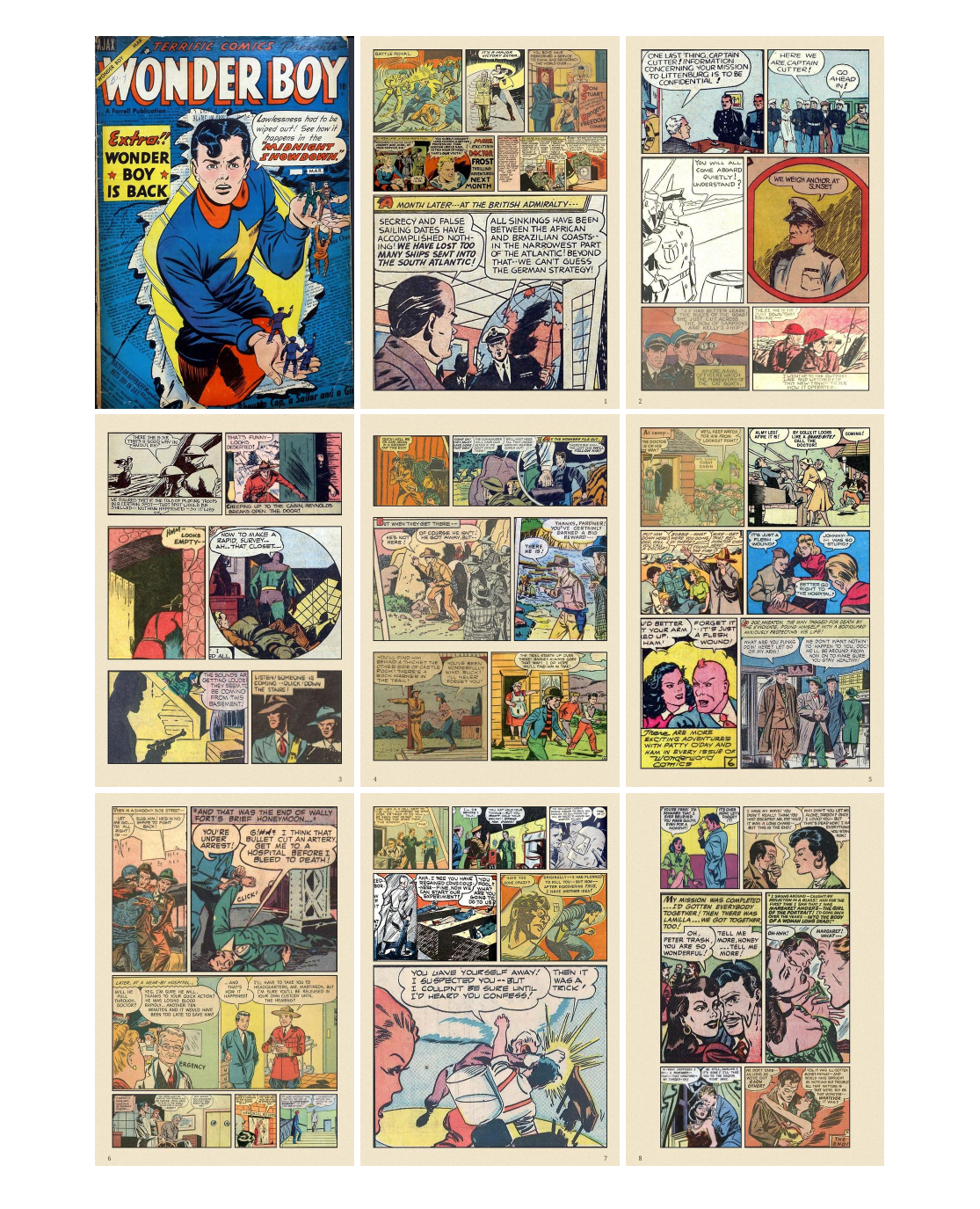}}
  \caption{\textbf{Comic sequences that do not exist (start $\rightarrow$ end).} The most coherent of the 944 comics: from the cover of \textit{Terrific Comics} No.~16, starring Wonder Boy (artist unknown, 1955), to the last panel of \textit{Adventures into the Unknown} No.~26 (King Ward, 1951).}
  \label{fig:comic_long}
\end{figure*}
\begin{figure*}[p]
  \centering
  \raisebox{-308.46936pt}{\includegraphics[trim=20 20 20 20]{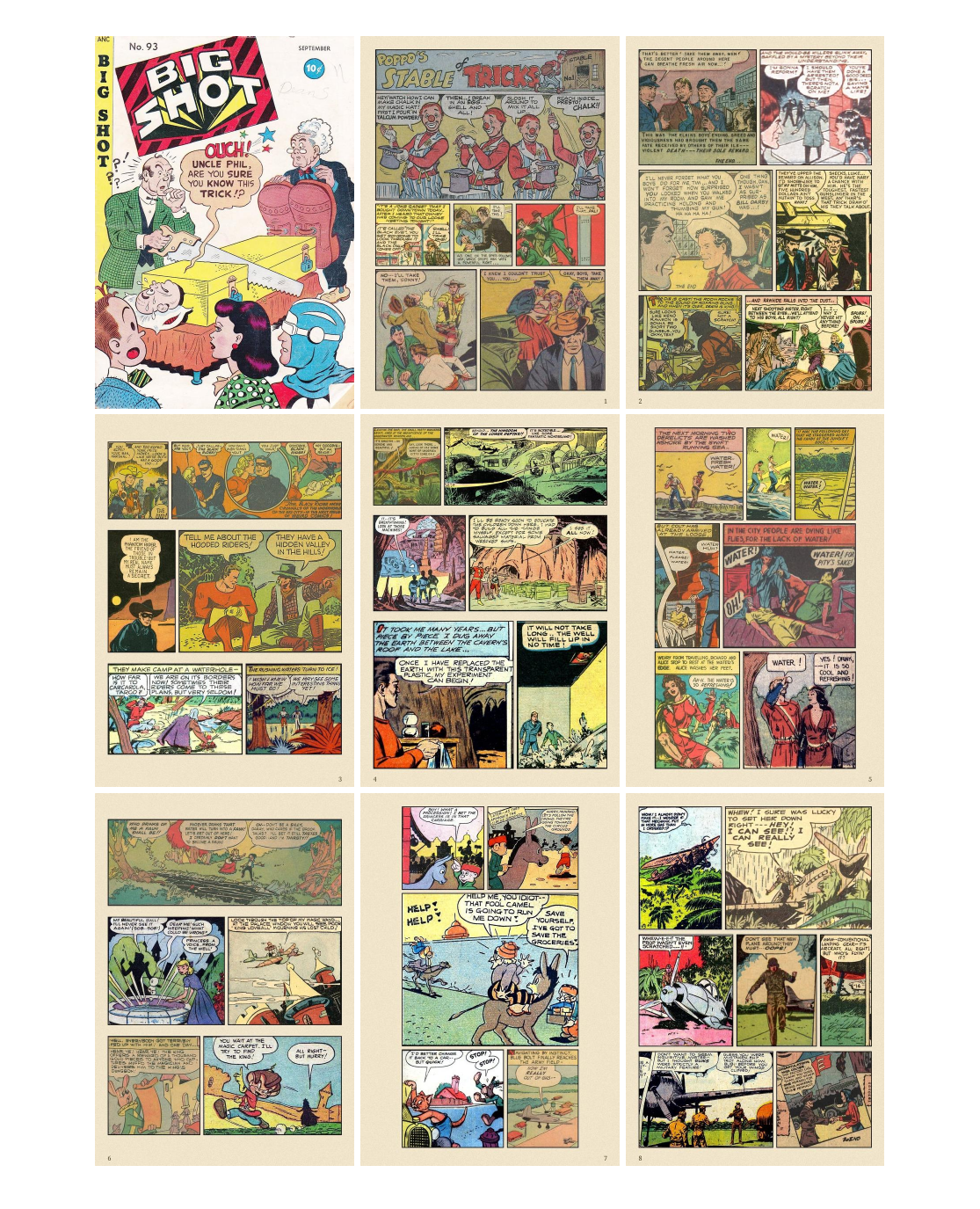}}
  \caption{\textbf{Comic sequences that do not exist (start $\rightarrow$ end), 2nd most coherent.} From the cover of \textit{Big Shot} No.~93 (1948) to the last panel of \textit{Shield-Wizard Comics} No.~9 (1942--43). See \cref{app:longcomic}.}
  \label{fig:comic_long_354}
\end{figure*}
\begin{figure*}[p]
  \centering
  \raisebox{-308.46936pt}{\includegraphics[trim=20 20 20 20]{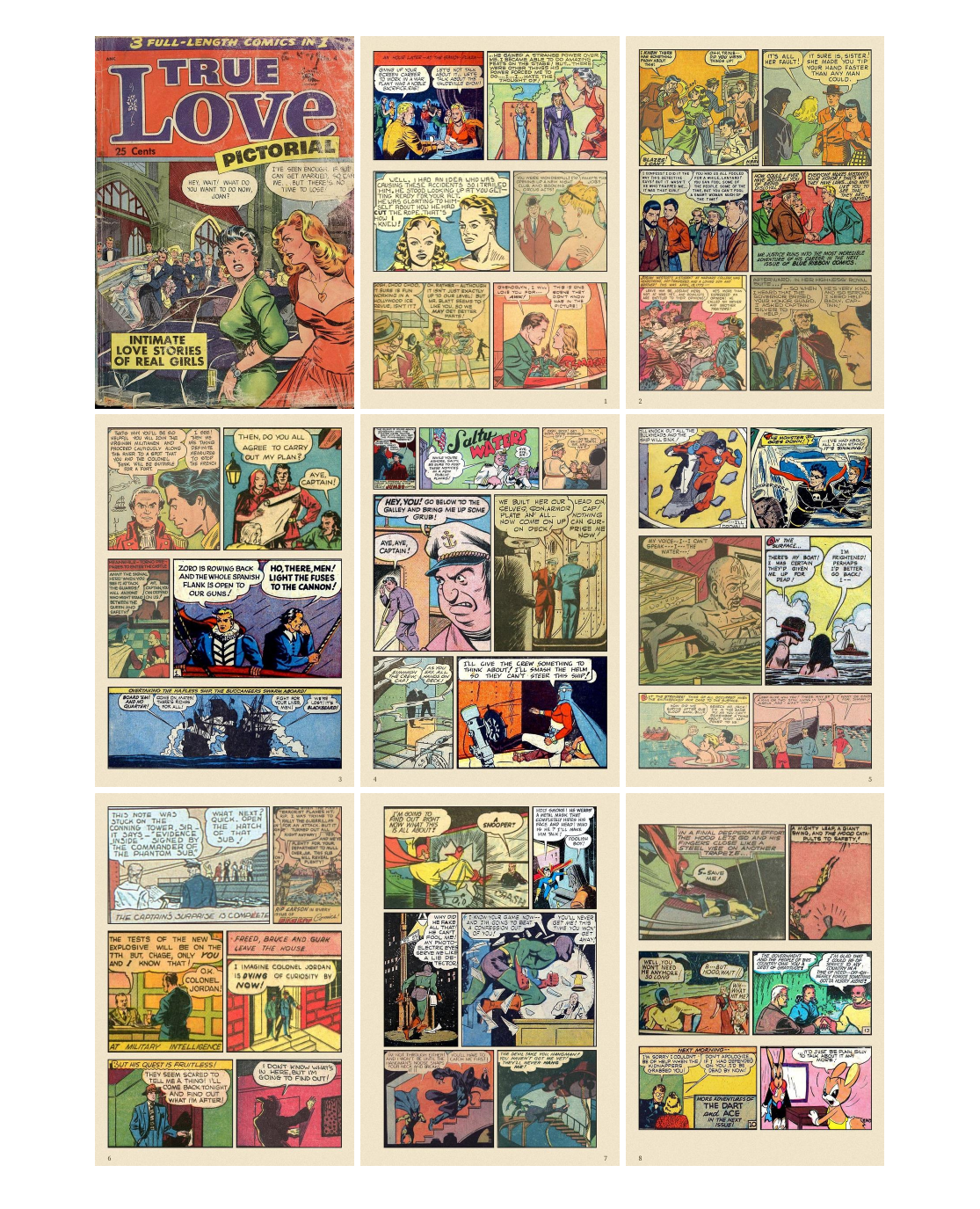}}
  \caption{\textbf{Comic sequences that do not exist (start $\rightarrow$ end), 3rd most coherent.} From the cover of \textit{True Love Pictorial} No.~4 (Matt Baker, 1953) to the last panel of \textit{Atomic Rabbit} No.~7 (artist unknown, 1957). See \cref{app:longcomic}.}
  \label{fig:comic_long_3093}
\end{figure*}
\begin{figure*}[p]
  \centering
  \raisebox{-308.46936pt}{\includegraphics[trim=20 20 20 20]{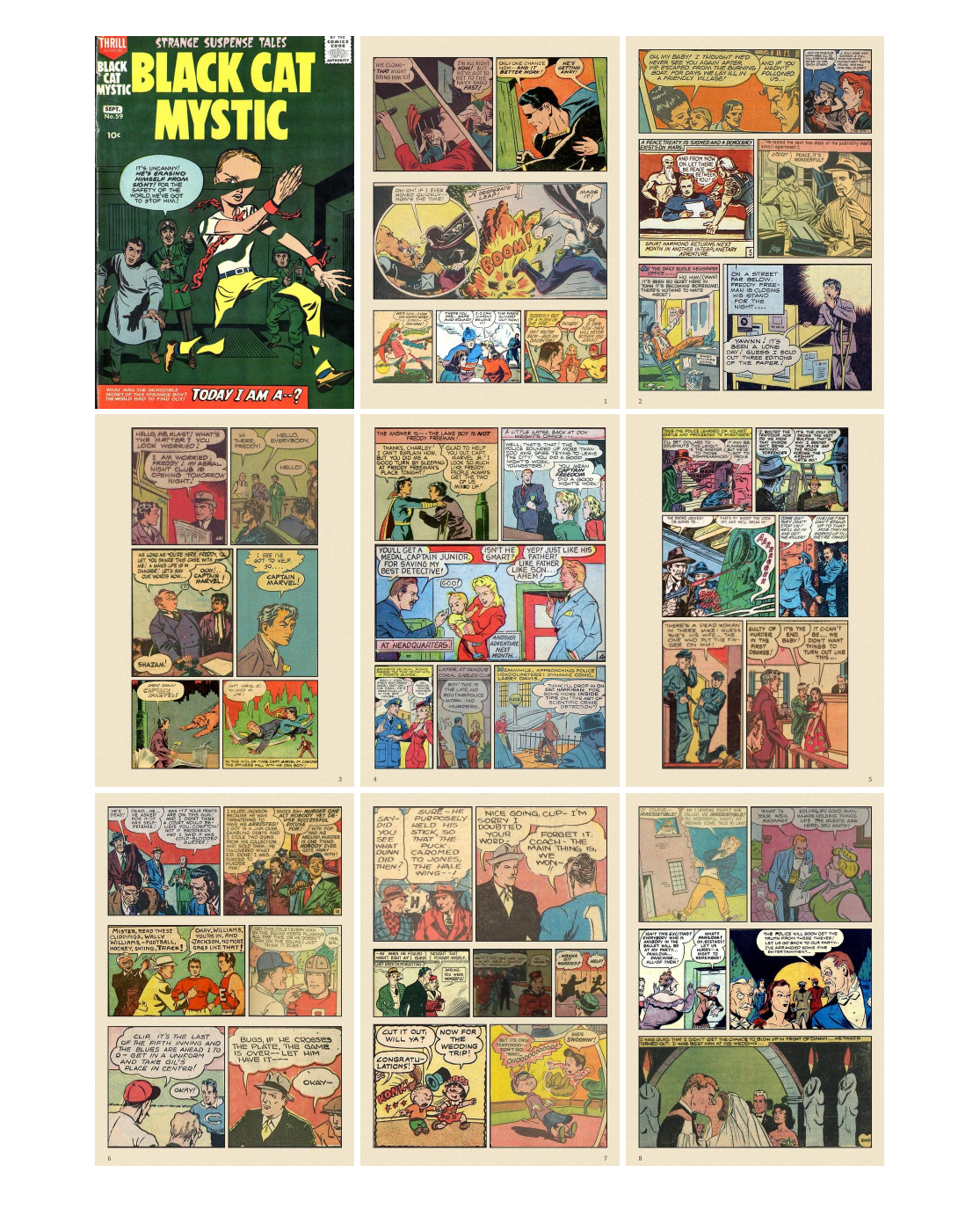}}
  \caption{\textbf{Comic sequences that do not exist (start $\rightarrow$ end), 4th most coherent.} From the cover of \textit{Black Cat Mystic} No.~59 (Jack Kirby and Joe Simon, 1957) to the last panel of \textit{Brides in Love} No.~11 (Vince Colletta, 1959). See \cref{app:longcomic}.}
  \label{fig:comic_long_426}
\end{figure*}
\begin{figure*}[p]
  \centering
  \raisebox{-308.46936pt}{\includegraphics[trim=20 20 20 20]{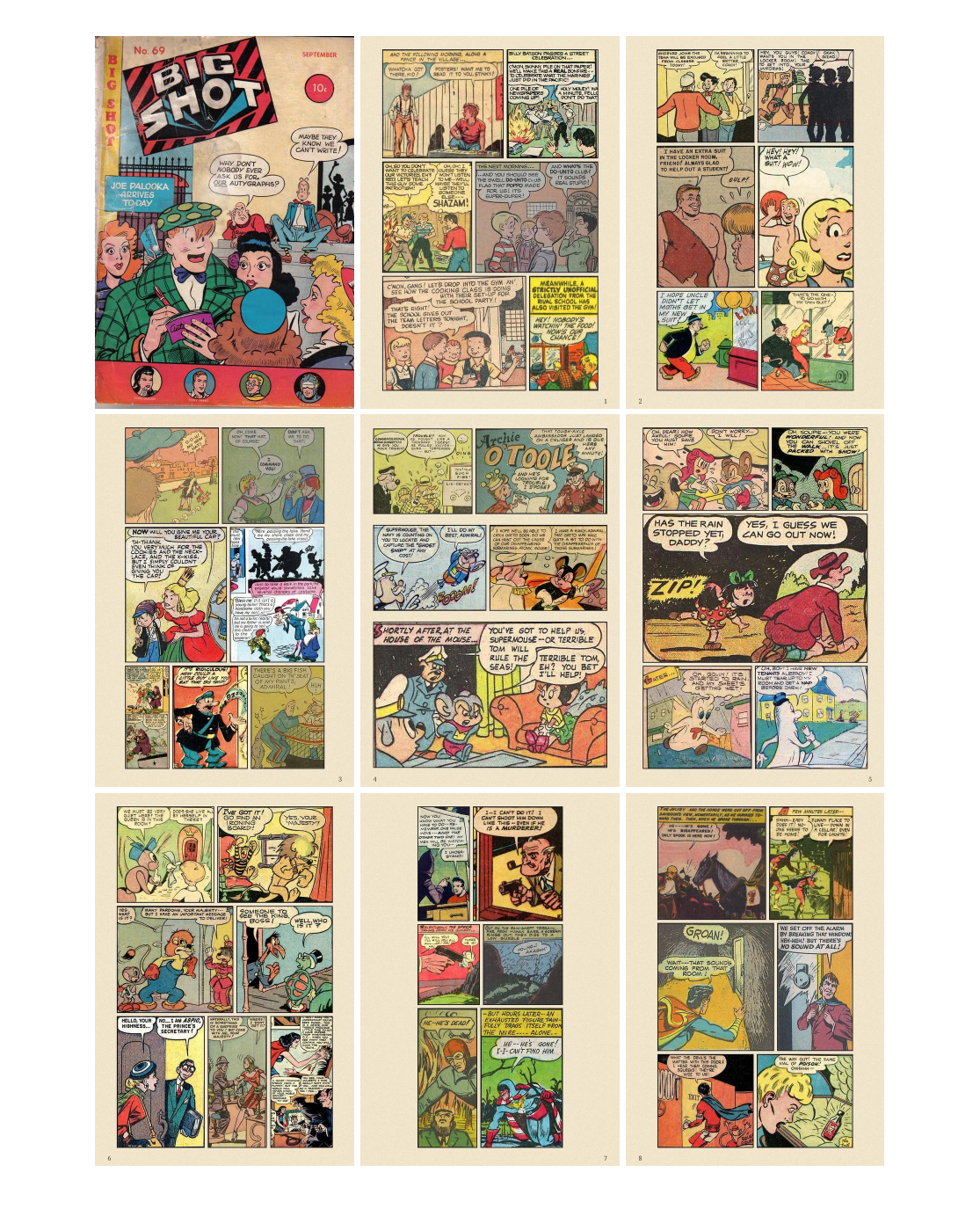}}
  \caption{\textbf{Comic sequences that do not exist (start $\rightarrow$ end), 5th most coherent.} From the cover of \textit{Big Shot} No.~69 (1946) to the last panel of \textit{Voodoo} No.~5 (Iger studio, 1953). See \cref{app:longcomic}.}
  \label{fig:comic_long_381}
\end{figure*}

\begin{figure*}[p]
  \centering
  \raisebox{-308.46936pt}{\includegraphics[trim=20 20 20 20]{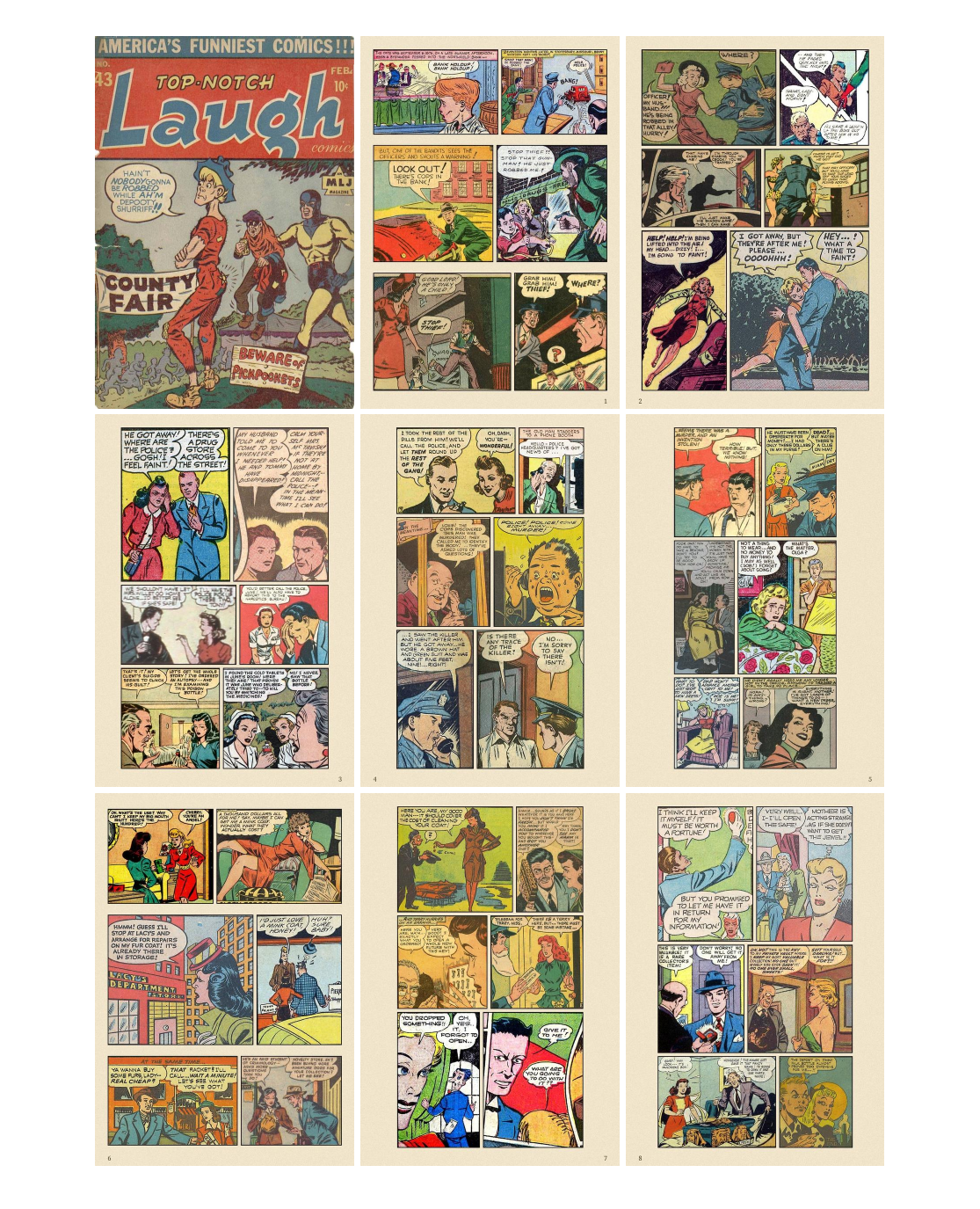}}
  \caption{\textbf{Comic sequences that do not exist (start $\downarrow$ end).} The most coherent sequence generated top-down from the cover of \textit{Top-Notch Laugh Comics} No.~43 to the last panel of \textit{Cat-Man Comics} No.~29. See \cref{app:longcomic}.}
  \label{fig:comic_long_fill_3061}
\end{figure*}
\begin{figure*}[p]
  \centering
  \raisebox{-308.46936pt}{\includegraphics[trim=20 20 20 20]{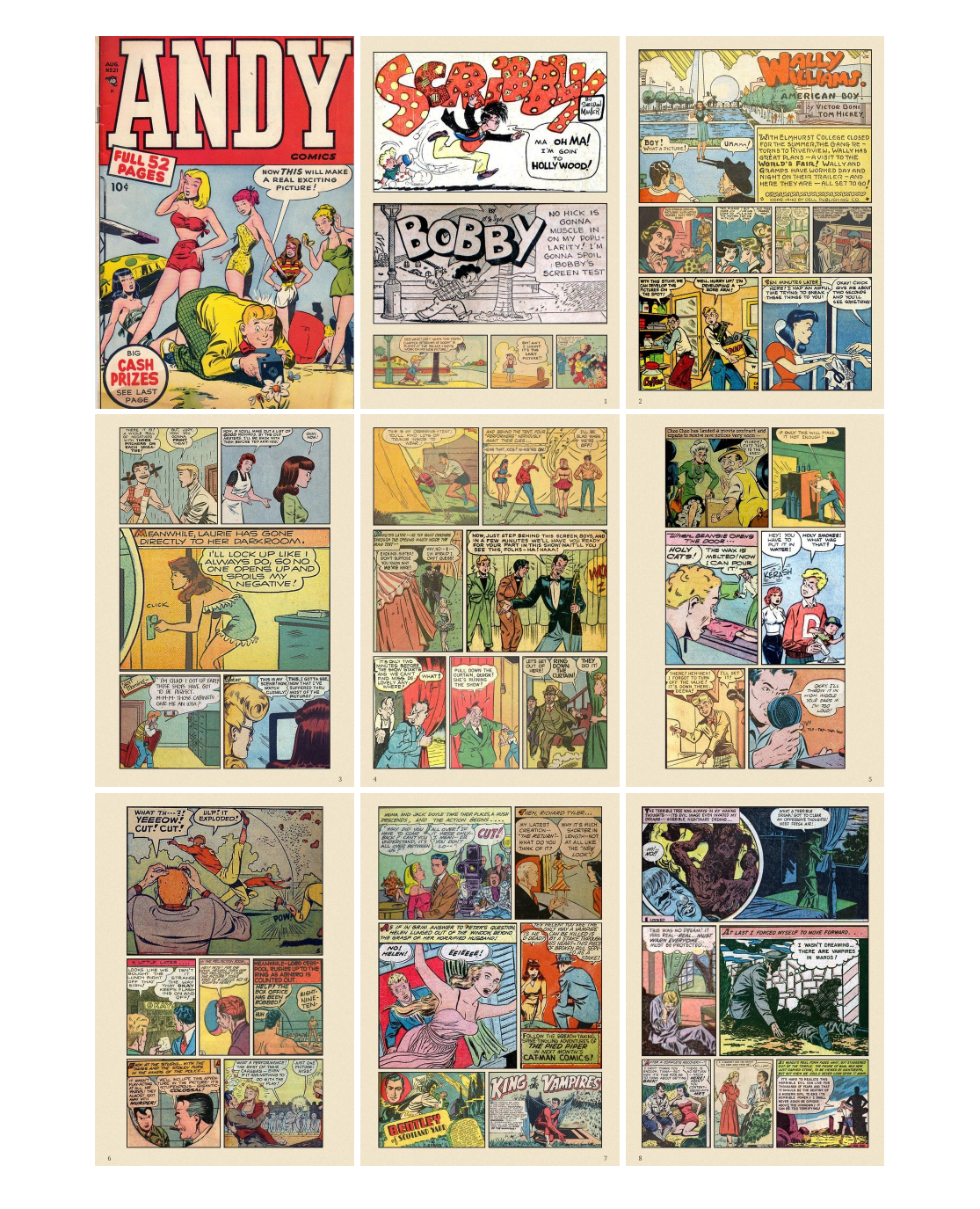}}
  \caption{\textbf{Comic sequences that do not exist (start $\downarrow$ end), 2nd most coherent.} The second most coherent sequence generated top-down from the cover of \textit{Andy Comics} No.~21 to the last panel of \textit{Baffling Mysteries}. See \cref{app:longcomic}.}
  \label{fig:comic_long_fill_223}
\end{figure*}
\begin{figure*}[p]
  \centering
  \raisebox{-308.46936pt}{\includegraphics[trim=20 20 20 20]{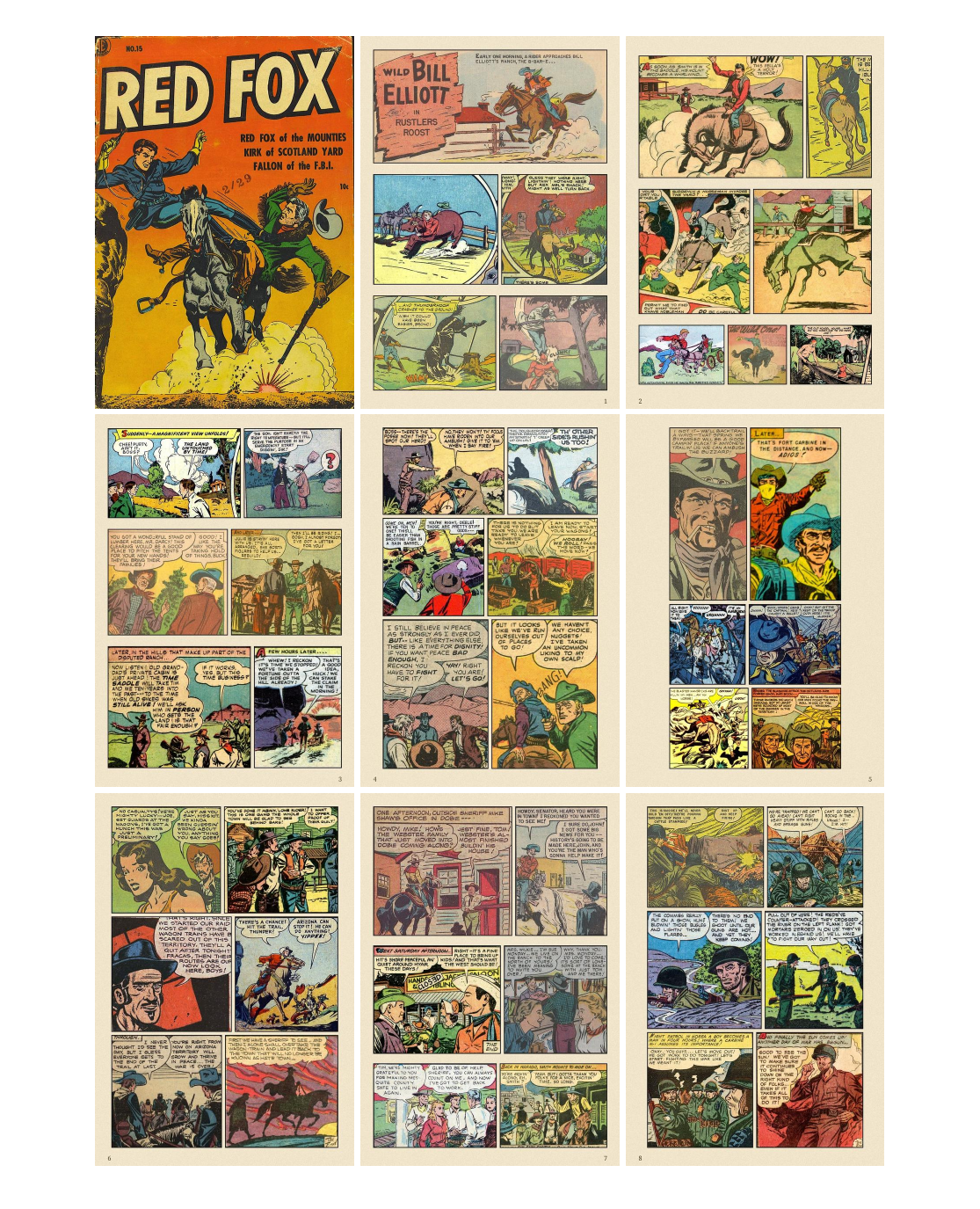}}
  \caption{\textbf{Comic sequences that do not exist (start $\downarrow$ end), 3rd most coherent.} The third most coherent sequence generated top-down from the cover of \textit{Red Fox} No.~15 to the last panel of \textit{Our Fighting Men in Action}. See \cref{app:longcomic}.}
  \label{fig:comic_long_fill_3795}
\end{figure*}
\begin{figure*}[p]
  \centering
  \raisebox{-308.46936pt}{\includegraphics[trim=20 20 20 20]{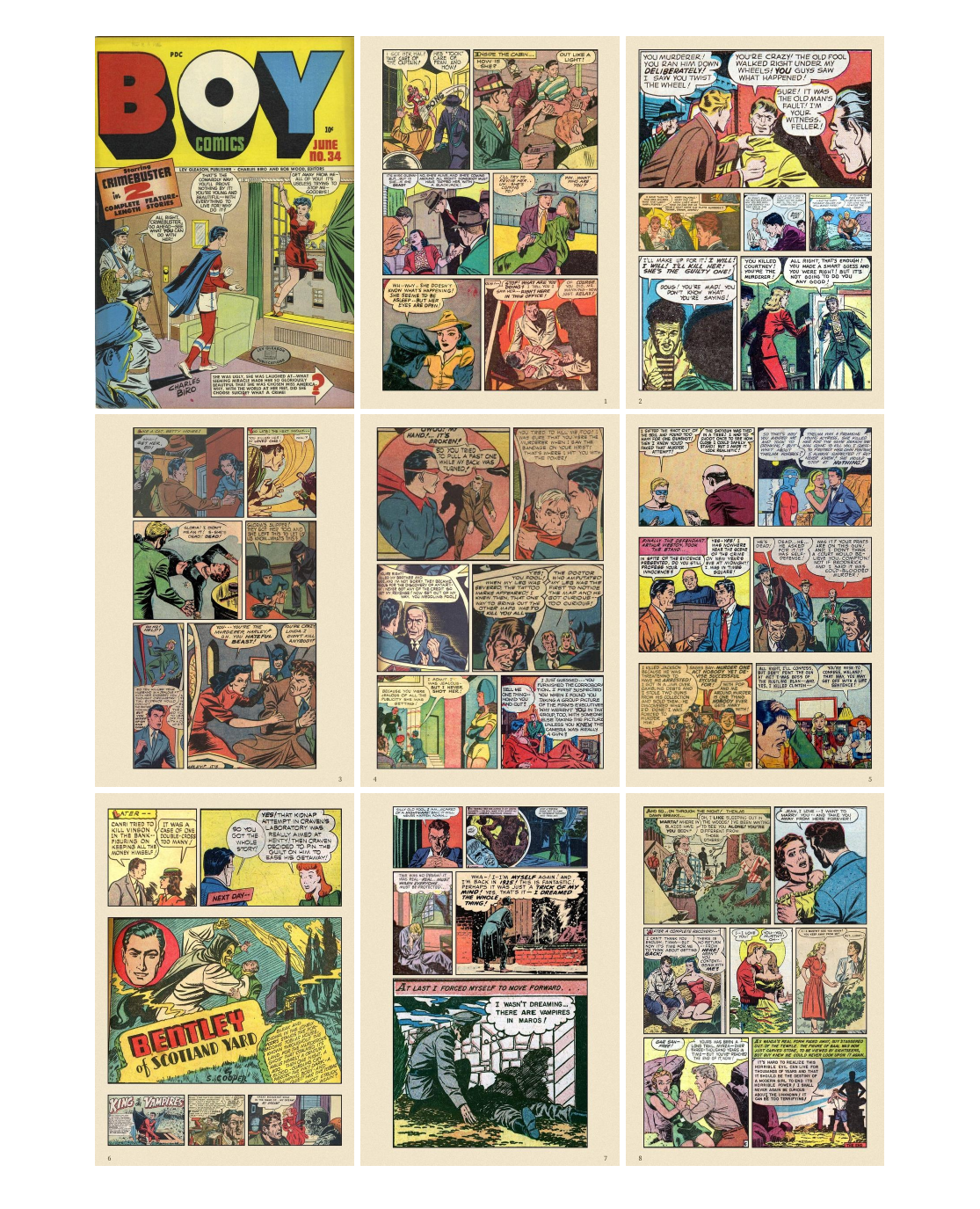}}
  \caption{\textbf{Comic sequences that do not exist (start $\downarrow$ end), 4th most coherent.} The fourth most coherent sequence generated top-down from the cover of \textit{Boy Comics} No.~34 to the last panel of \textit{Baffling Mysteries}. See \cref{app:longcomic}.}
  \label{fig:comic_long_fill_3461}
\end{figure*}
\begin{figure*}[p]
  \centering
  \raisebox{-308.46936pt}{\includegraphics[trim=20 20 20 20]{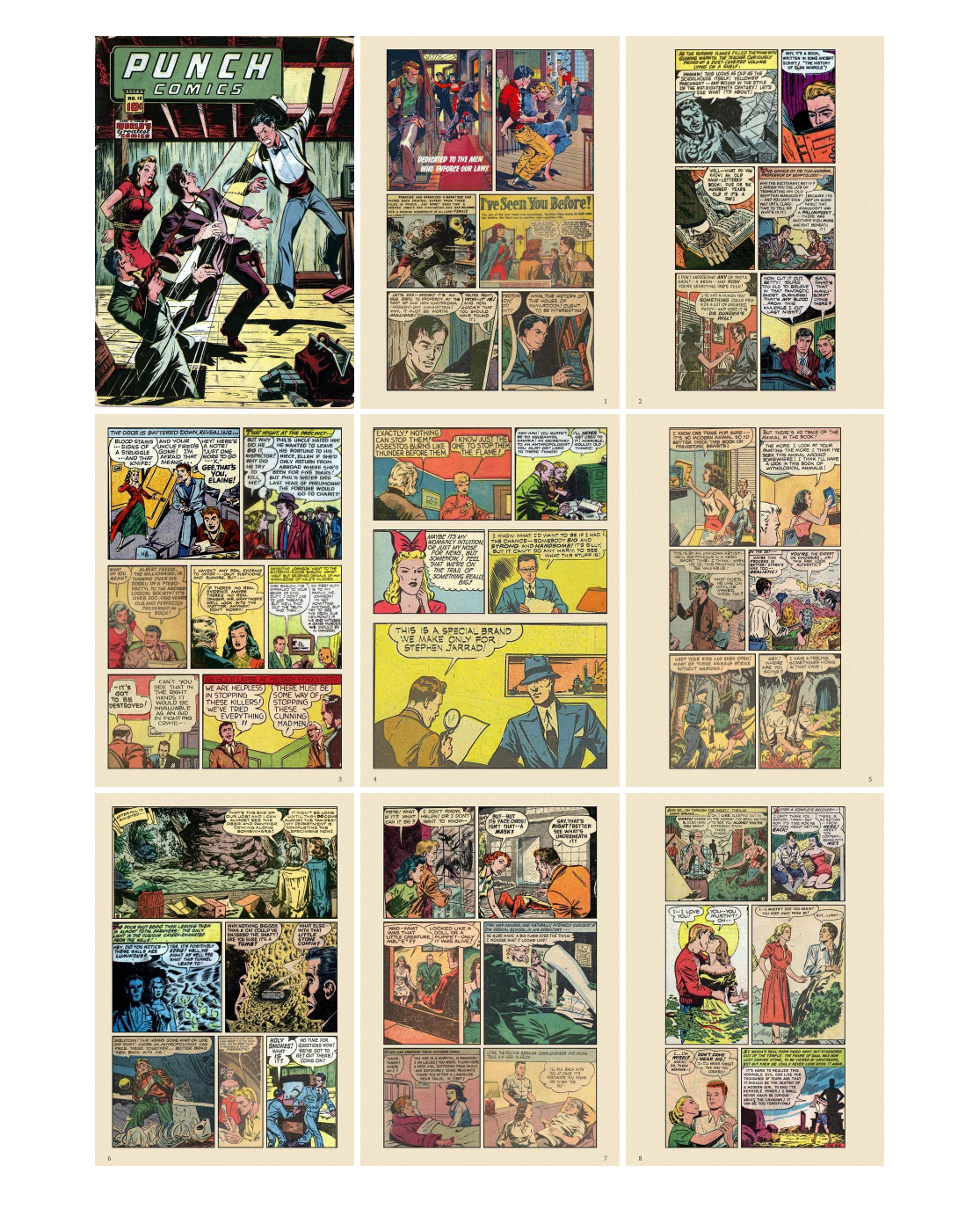}}
  \caption{\textbf{Comic sequences that do not exist (start $\downarrow$ end), 5th most coherent.} The fifth most coherent sequence generated top-down from the cover of \textit{Punch Comics} No.~18 to the last panel of \textit{Baffling Mysteries}. See \cref{app:longcomic}.}
  \label{fig:comic_long_fill_2384}
\end{figure*}

\end{document}